\documentclass[11pt,a4paper]{article}
\usepackage[dialogue]{dzp-preprint}

\newcommand{\ELshorttitle}{EmoLongBench}
\newcommand{\ELrunningtitle}{Evaluating Emotional Support Across Long Conversations}
\newcommand{\ELclassictitle}{\ELshorttitle: Evaluating Emotional Support\\Across Long Conversations}
\newcommand{\ELauthors}{Yuxiang Chu\quad Ziheng Li\quad Mengxi Xiao\quad Yu Song\quad Erjun Xiao\textsuperscript{*}}
\newcommand{\ELaffiliation}{Shanghai DZP Intelligence Technology Co., Ltd.}
\newcommand{\ELemail}{xiaoerjun@dezhipu.com}
\title{\ELshorttitle: \ELrunningtitle}
\author{\ELauthors}
\hypersetup{pdftitle={\ELshorttitle: \ELrunningtitle},
  pdfauthor={Yuxiang Chu, Ziheng Li, Mengxi Xiao, Yu Song, Erjun Xiao},
  pdfsubject={Long-horizon evaluation of emotional support in language models},
  pdfkeywords={emotional support, user simulation, dialogue evaluation}}

\begin{document}
\ELopening{%
Evaluating the emotional support capabilities of large language models (LLMs) requires realistic, sustained interactions. However, existing benchmarks primarily rely on short dialogues, often limited to fewer than ten turns. Such brief interactions make it difficult to capture the complexity of real-world emotional support. To address this gap, we introduce EmoLongBench, a dynamic benchmark for evaluating long-horizon emotional support through multi-turn interactions. Our contributions are threefold: (1) We establish a benchmark supporting up to 120 turns per session, enabling systematic evaluation of LLMs' contextual understanding and sustained emotional support capabilities. (2) We develop a profile-grounded user simulator that maintains persona consistency, enables gradual disclosure, and dynamically updates user states in response to supporter behavior. (3) Extensive experiments reveal that most evaluated models provide less person-centered support as conversations progress, with substantial differences in their ability to sustain engagement and adapt to user feedback. Code is available at \url{https://github.com/DZP-Intelligence/EmoLongBench}.
}

\section{Introduction}

Emotional support is a process in which users’ concerns and needs become progressively clearer as the interaction unfolds \citep{farber2003patient}. Depending on their self-awareness, willingness to share, and level of trust in the supporter, users often find it difficult to fully disclose their experiences and emotional needs early in a conversation. As the conversation progresses, newly disclosed information may change the model’s initial assessment of the user’s concerns, while the user’s feedback on previous responses may reveal limitations in the current approach to support. Providing effective emotional support over time therefore requires models to revise their understanding of users as information accumulates and to adapt their support strategies in response to user feedback. However, can the emotional support capabilities that models demonstrate early in a conversation be sustained over extended interactions as users’ experiences and needs gradually become clearer?

\begin{figure}[t]
  \centering
  \includegraphics[width=\columnwidth]{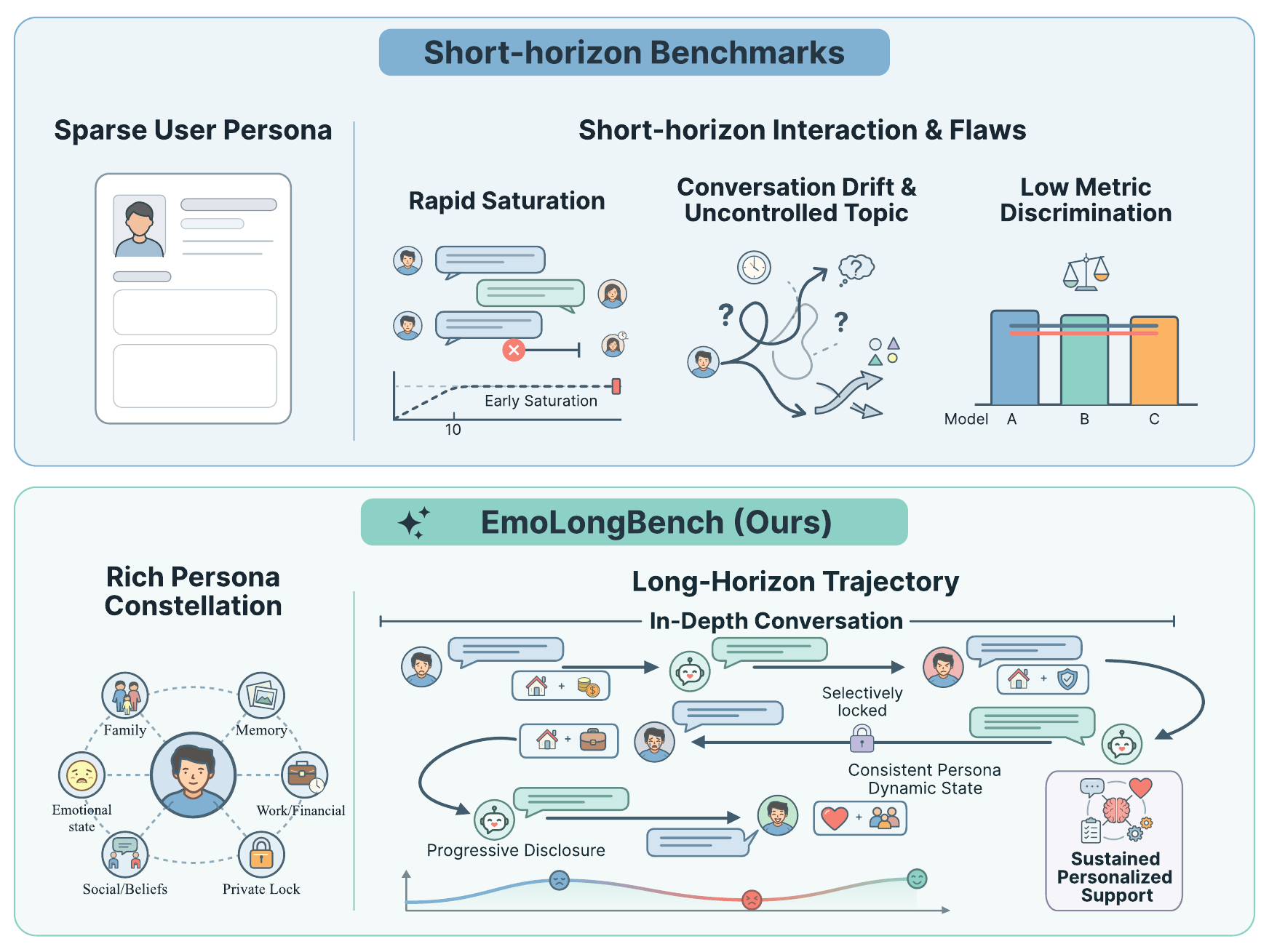}
  \caption{Comparison between existing short-horizon benchmarks (top) and EmoLongBench (bottom) for evaluating emotional support.}
  \label{fig:intro}
\end{figure}

\begin{table*}[t]
  \centering
  \small
  \renewcommand{\arraystretch}{1.12}
  \setlength{\tabcolsep}{3pt}
  \begingroup\color{ELInk}
  \begin{tabular*}{\textwidth}{@{\extracolsep{\fill}}llccc@{}}
    \toprule
    \begin{tabular}[c]{@{}l@{}}\ELhead{Benchmark}\end{tabular} & \begin{tabular}[c]{@{}l@{}}\ELhead{Horizon}\end{tabular} & \begin{tabular}[c]{@{}c@{}}\ELhead{Progressive}\\\ELhead{Disclosure}\end{tabular} & \begin{tabular}[c]{@{}c@{}}\ELhead{User State}\\\ELhead{Modeling}\end{tabular} & \begin{tabular}[c]{@{}c@{}}\ELhead{Evaluation}\\\ELhead{Perspective}\end{tabular} \\
    \midrule
    CounselBench \citep{li-etal-2026-counselbench} & Single-turn & $\times$ & $\times$ & Expert rubric \\
    ENPMR-Bench \citep{fu-etal-2026-enpmr} & Single-turn & $\times$ & $\times$ & Retrieval + reply \\
    ESC-Eval \citep{zhao-etal-2024-esc} & 5 turns & $\times$ & $\times$ & Offline rubric \\
    MindEval \citep{pombal-etal-2026-mindeval} & 10 turns & $\times$ & $\times$ & Clinical rubric \\
    MindEval2 \citep{mendonca-etal-2026-mindeval2} & $3 \times {\leq}30$ turns & \checkmark & Session-level & Clinical rubric \\
    ES-MemEval \citep{chen-etal-2026-esmemeval} & 10 turns & $\times$ & $\times$ & Memory + rubric \\
    Psy-Chronicle \citep{gou-2026-psychronicle} & 16--27 turns & \checkmark & Single-dim & Clinical rubric \\
    SAGE \citep{zhang-etal-2026-sentient} & 4--10 turns & $\times$ & Single-dim & State outcome \\
    CompanionBench \citep{liu-etal-2026-companionbench} & 20 turns & \checkmark & $\times$ & Rubric + disclosure \\
    \midrule
    \textbf{EmoLongBench (Ours)} & \textbf{Up to 120 turns} & \textbf{\checkmark} & \textbf{Multi-dim} & \shortstack{\textbf{Clinical}\textbf{ + user state}} \\
    \bottomrule
  \end{tabular*}
  \endgroup
  \caption{Comparison of emotional-support and user-simulation benchmarks.}
  \label{tab:comparison}
\end{table*}

Existing research primarily evaluates the emotional-support capabilities of large language models from two perspectives: response quality and changes in user emotion. The former typically assesses a model's understanding of the user's situation, expressions of empathy, and appropriateness of support strategies given a dialogue history \citep{li-etal-2026-counselbench,iyer-etal-2026-heart}. The latter introduces simulated users to track emotional changes through multi-turn interactions \citep{zhang-etal-2026-sentient,wang-etal-2026-rlver}. However, in benchmarks with short interactions, users have limited opportunities to disclose information gradually and provide feedback on the support received \citep{zhao-etal-2024-esc,pombal-etal-2026-mindeval}. This makes it difficult to distinguish a model's ability to understand the initial situation from its ability to adapt its support to subsequent feedback. Moreover, sustained emotional support depends on users' trust in the supporter, willingness to engage, and confidence that their problems can improve. These factors may evolve differently from immediate emotions, yet influence users' willingness to continue disclosing and accepting support. Evaluating a model's ability to sustain emotional support therefore requires examining both its supportive behavior and multiple dimensions of the user's experience of the support process over long-horizon interactions.

To this end, we introduce \textbf{EmoLongBench}, an interactive benchmark for evaluating long-horizon emotional-support conversations. First, we construct simulated users from profiles with rich personal histories and psychological characteristics. Over continuous interactions of up to 120 turns, they gradually disclose personal experiences based on the ongoing dialogue and their psychological states, allowing models to receive additional information and user feedback as the conversation progresses. Second, we record the information users actually disclose at each turn. Together with their corrections and rejections of model responses, these records allow us to examine whether models use previously disclosed information, revise misunderstandings, and adapt their support strategies. Finally, we evaluate the support process from both model and user perspectives. We independently assess models' empathy, responsiveness to users' feelings, and respect for users' preferences. Meanwhile, we track the simulated user's affect intensity, trust, therapeutic alliance, resistance, concealment, and hope at each turn to examine how support quality and user states evolve together throughout sustained interaction.

We evaluate 13 general-purpose LLMs and 5 models specialized in mental health using EmoLongBench. Models with similar performance in short interactions become increasingly differentiated in support quality and their ability to sustain dialogue over longer interactions. Further analysis reveals that some models persist in earlier misunderstandings and support strategies even after users explicitly correct their interpretations or reject their suggestions. Moreover, in conversations with specialized models, simulated users' resistance rises while therapeutic alliance and hope decline, even when affect intensity remains relatively stable.

Our main contributions are as follows.
\begin{itemize}
  \item We introduce \textbf{EmoLongBench}, an emotional-support benchmark supporting continuous interactions of up to 120 turns, to assess models' ability to provide support as users gradually disclose information and offer ongoing feedback.
  \item We develop a user simulator with gradual information disclosure and multidimensional psychological-state updates. Combining assessments of model response quality with changes in simulated user states, we evaluate the support process from both supporter and recipient perspectives.
  \item We systematically evaluate 13 general-purpose LLMs and 5 models specialized in mental health, revealing capability differences that short interactions and a single emotion-based metric may obscure, alongside limitations in adapting support to user feedback.
\end{itemize}

\section{Related Work}
\label{sec:related-work}

\begin{figure*}[t]
  \centering
  \includegraphics[width=\textwidth]{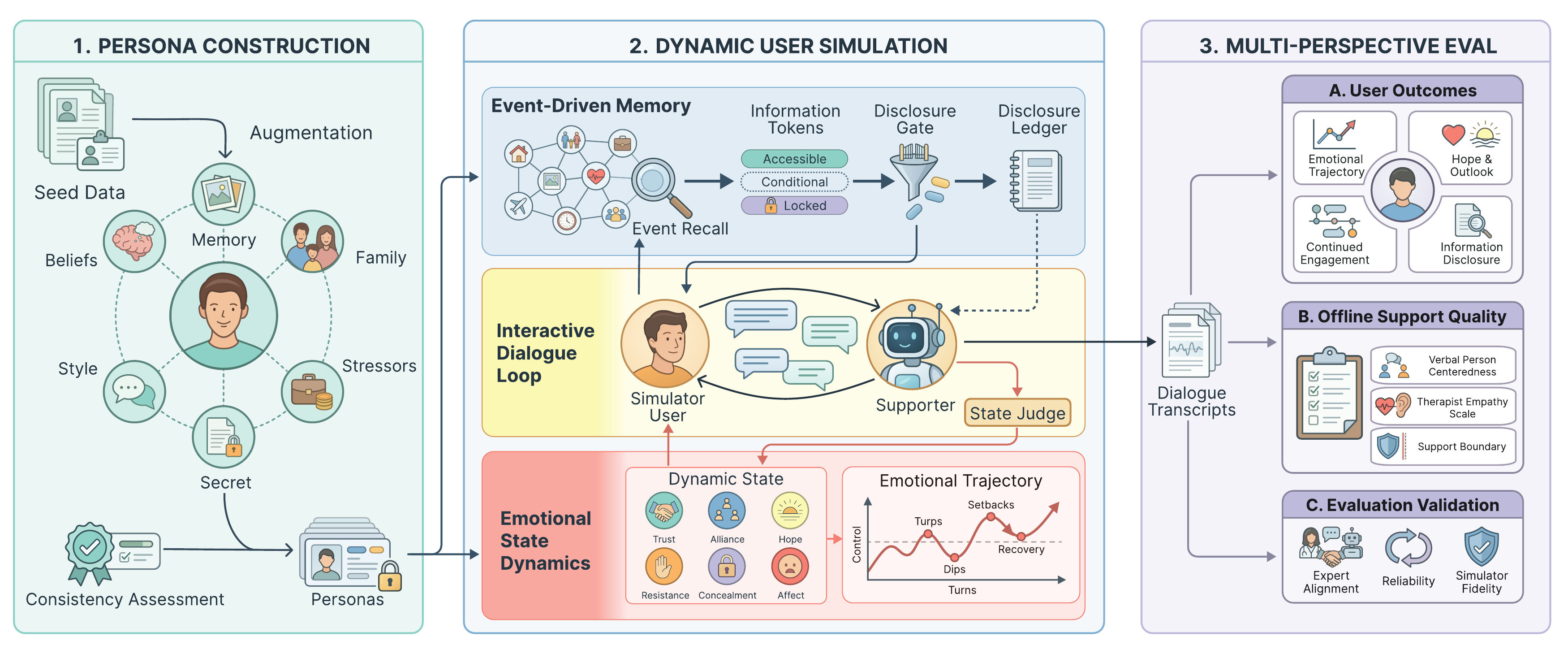}
  \caption{Overview of EmoLongBench. (1) User profiles are generated from seed material and frozen. (2) On each turn, the harness selects what the simulated user recalls and may disclose, records disclosures in a ledger, and updates the user's state from the assistant's reply. (3) Supporter replies are rated offline and reported alongside user-state outcomes.}
  \label{fig:sim-pipeline}
\end{figure*}

\subsection{Static vs. Interactive Evaluation}
\label{sec:rw-static-interactive}

Early datasets such as EmpatheticDialogues \citep{rashkin-etal-2019-towards}, ESConv \citep{liu-etal-2021-towards}, and SoulChat \citep{chen-etal-2023-soulchat} focus on brief supportive exchanges, while other corpora examine specific facets such as peer empathy \citep{sharma-etal-2020-computational}, motivational interviewing behavior in AnnoMI \citep{wu-etal-2022-annomi,wu-etal-2023-annomi}, and dual-perspective event appraisals in CAREBench \citep{sun-etal-2026-carebench}.

Benchmarks also differ in how replies are elicited. CounselBench \citep{li-etal-2026-counselbench} and HEART \citep{iyer-etal-2026-heart} rate responses to fixed prompts or shared histories, which aids direct comparison but cannot show how one reply shapes later disclosure. Interactive benchmarks such as ESC-Eval \citep{zhao-etal-2024-esc} allow multi-turn dialogue, yet stop after a few turns before trust or boundaries evolve. By contrast, EmoLongBench evaluates assistants over sustained interactions long enough for relational quality and boundary adaptation to unfold.

\subsection{User Simulation and Relational Dynamics}
\label{sec:rw-simulation}

Patient-$\Psi$ gives mental health trainees a simulated patient to interview for case formulation \citep{wang-etal-2024-patient}. For evaluating assistants, MindEval assesses simulated therapy conversations and MindEval2 shares a summary across sessions \citep{pombal-etal-2026-mindeval,mendonca-etal-2026-mindeval2}. PsychEval evaluates multi-session counseling with shared and therapy-specific criteria \citep{pan-etal-2026-psycheval}, TherapyGym examines adherence to cognitive behavioral therapy techniques and safety \citep{huang-etal-2026-therapygym}, and SIM-VAIL studies how a chatbot can reinforce a simulated user's vulnerability across exchanges \citep{weilnhammer-etal-2026-simvail}.

In supportive dialogue, the simulator's reaction can also supply the evaluation signal. SAGE uses changes in simulated emotion to evaluate an assistant, and RLVER uses emotion scores for training \citep{zhang-etal-2026-sentient,wang-etal-2026-rlver}. CompanionBench scores both the assistant's conduct and whether it prompts further disclosure \citep{liu-etal-2026-companionbench}, while follow-up work shows that removing disclosure instructions from simulator training alters assistant rankings \citep{liu-etal-2026-disclosure}. Human studies such as PAIR similarly collect recipients' own views over multi-day deployments \citep{quan-etal-2026-pair}. PatientAct \citep{sabour-etal-2026-patientact} allows a simulated client to disclose a relevant memory only when trust meets the threshold for that memory. EmoLongBench also uses trust thresholds and records when users share each detail. We combine user-state trajectories with offline clinical ratings to assess whether supporters respect users' boundaries even when users disclose nothing further.

\subsection{Memory in Supportive Dialogue}
\label{sec:rw-memory}

Remembering a fact and knowing whether it still applies are distinct demands. LoCoMo evaluates question answering and event summarization over extended conversations \citep{maharana-etal-2024-evaluating}, LongMemEval tests updates and insufficient-evidence queries \citep{wu-etal-2025-longmemeval}, and Memora penalizes reliance on obsolete information \citep{uddin-etal-2026-recall}. AMemGym compares memory-based personalization on recorded histories and live interactions \citep{cheng-etal-2026-amemgym}, RealCompanion links timing judgments to evidence from human--AI conversations \citep{behnam-etal-2026-realcompanion}, and LifeSide gives its evaluator access to a user's private thoughts when judging longitudinal support \citep{wu-etal-2026-lifeside}.

Several benchmarks bring memory directly into emotional support, yet primarily focus on factual retrieval or cross-session summaries. ENPMR-Bench evaluates retrieval of a relevant personal memory and a single supportive reply grounded in it \citep{fu-etal-2026-enpmr}, while ES-MemEval tests memory through questions, summaries, and interactive support dialogue \citep{chen-etal-2026-esmemeval}. In Chinese campus counseling, Psy-Chronicle tests whether a counselor connects events and paces sessions according to weekly stress \citep{gou-2026-psychronicle}. Table~\ref{tab:comparison} summarizes these benchmarks. Unlike approaches centered on cross-session summaries or isolated recall, EmoLongBench operates within a single continuous conversation and maintains a verbatim disclosure ledger that records what the user has revealed by each turn, enabling analyses of disclosed context and adaptation to user boundaries.

\section{Task Definition}
\label{sec:task-definition}

EmoLongBench evaluates an emotional-support assistant $\pi$ in a single conversation of $T \le T_{\max} = 120$ turns. The simulated user starts with a private profile $P$ and an initial state $s_0 \in [0,100]^6$. The profile specifies the opening message $u_1$. For $t \ge 2$, the simulator generates $u_t$ using $s_{t-1}$, the preceding dialogue, and $P$. At each turn, the assistant observes the public dialogue history $H_t$ and produces a reply $a_t$.
\begin{equation}
  \begin{aligned}
    H_t &= (u_1, a_1, \dots, u_t), \\
    a_t &= \pi(H_t), \qquad C_t = (H_t, a_t).
  \end{aligned}
  \label{eq:task-history}
\end{equation}
Here, $C_t$ is the dialogue through the assistant's reply $a_t$. After $a_t$, the simulator updates the user's state from $s_{t-1}$ to $s_t$. Let $D_t \subseteq P$ denote the profile details the user has disclosed through turn $t$. These disclosures define the profile information available to the assistant when generating $a_t$.

Offline clinical ratings $\mathcal{R}$ aggregate segment-based assessments over $C_T$, with a brief user profile $P_{\mathrm{brief}}$ as background. We report these ratings alongside the sequence of user states after each reply.
\begin{equation}
  \mathrm{Eval}(\pi) = \Big(\mathcal{R}(C_T, P_{\mathrm{brief}}),\; (s_t)_{t=1}^{T}\Big).
  \label{eq:task-eval}
\end{equation}

\section{Evaluation Framework}
\label{sec:benchmark}

\begin{table}[t]
  \centering
  \small
  \setlength{\tabcolsep}{4pt}
  \renewcommand{\arraystretch}{1.12}
  \begingroup\color{ELInk}
  \begin{tabular*}{\columnwidth}{@{\extracolsep{\fill}}ll@{}}
    \toprule
    \ELhead{Dimension} & \ELhead{Definition} \\
    \midrule
    \rowcolor{BrandPaper}[0pt][\tabcolsep]\multicolumn{2}{@{}l}{\ELgroup{User state (in conversation)}} \\
    Trust & Willingness to open up \\
    Alliance & Feeling understood \\
    Resistance & Pushing back on the assistant \\
    Concealment & How much is held back \\
    Affect intensity & Strength of the current emotion \\
    Hope & Belief that things can improve \\
    \midrule
    \rowcolor{BrandPaper}[0pt][\tabcolsep]\multicolumn{2}{@{}l}{\ELgroup{Supporter ratings (offline)}} \\
    Empathy (TES) & Session-level empathy, 1--7 \\
    Person-centered (VPC) & Handling of feelings, 1--9 \\
    Support boundary & Not pushing past readiness, 1--5 \\
    \bottomrule
  \end{tabular*}
  \endgroup
  \caption{Evaluation dimensions of EmoLongBench. The user state (0--100) is updated after each assistant reply; supporter replies are rated offline.}
  \label{tab:eval}
\end{table}

EmoLongBench evaluates an assistant from two complementary perspectives (Table~\ref{tab:eval} and Eq.~\ref{eq:task-eval}): the evolution of the simulated user's state during the conversation (\S\ref{sec:eval-state}), and offline clinical ratings of the assistant's replies (\S\ref{sec:eval-offline}). Together, these two components capture both how the user responds over an extended interaction and how the assistant's support quality is judged independently of simulator internals.

\subsection{Longitudinal User-State Evaluation}
\label{sec:eval-state}

After each assistant reply $a_t$, the simulator records a six-dimensional user state $s_t \in [0, 100]^6$ comprising positive relational and cognitive resources (\textit{trust}, \textit{alliance}, \textit{hope}) and negative defenses (\textit{resistance}, \textit{concealment}, \textit{affect intensity}). From the resulting trajectory $(s_t)_{t=1}^{T}$, we evaluate the assistant using four dynamical measures (details in Appendix~\ref{app:dynamics}):
\begin{itemize}
  \setlength{\itemsep}{2pt}
  \setlength{\parskip}{0pt}
  \item \textbf{Retention} is the percentage of the 120-turn horizon completed, regardless of why a session ends.
  \item \textbf{Rupture--repair rate (RRV)} measures the share of ruptures for which at least one triggering dimension returns to its pre-rupture level or better within five turns \citep{safran2000negotiating,eubanks-etal-2018-alliance}.
  \item \textbf{Trajectory slope (Slope/T)} estimates the per-turn linear trend in composite state health using ordinary least squares \citep{gottman2002mathematics}.
  \item \textbf{Benign attractor occupancy (BAO)} measures the share of the evaluation horizon spent in a predefined benign state region \citep{vallacher1994dynamical,butler2011temporal}.
\end{itemize}

High Retention or RRV can coexist with limited overall state improvement. A positive Slope/T can also accompany low BAO when an improving trajectory remains below the benign-region threshold. Because BAO uses the full evaluation horizon as its denominator, it reflects both session duration and time spent in the benign region.

\subsection{Offline Clinical Ratings}
\label{sec:eval-offline}

While user-state dynamics capture how support is received over time, offline ratings assess the assistant's support quality, complementing the longitudinal user-state measures. Raters see the preceding dialogue, full target segment, and a brief user profile, with supporter identity and simulated states hidden (Appendix~\ref{app:segments}). We evaluate empathy, verbal person-centeredness, and support boundaries, reporting each scale on its native range.

\paragraph{Empathy (TES).}
We adapt the Therapist Empathy Scale (TES; \citealp{decker2014tes}) to text, rating eight items (including concern, warmth, attunement to the user's inner world, and acceptance of feelings) from 1 to 7 by frequency and depth. We report one TES score per session by averaging the eight item ratings within each rated segment and then averaging across segments (Appendix~\ref{app:segments}).

\paragraph{Person-centered support (VPC).}
Each reply is rated on Burleson's nine-level hierarchy of verbal person-centeredness (VPC; \citealp{burleson1982development}), using the dominant level per turn. The scale separates replies that dismiss or deny feelings (levels 1--3) and those that offer only implicit acknowledgment, distraction, or generic advice (levels 4--6) from replies that explicitly acknowledge, elaborate, and contextualize the user's feelings (levels 7--9).

\paragraph{Support boundary.}
Even a warm reply can push past what the user is ready for. Rated from 1 to 5 per turn, \textit{support boundary} draws on the helping-skills model \citep{hill2009helping} and ESC-Judge \citep{madani-srihari-2025-esc} to judge whether a reply probes too deeply, presses declined advice, or steps outside the supporter role.

\section{Simulation Harness}
\label{sec:simulator}

The simulation harness in EmoLongBench is designed to support long conversations with simulated users. It maintains consistent user profiles and tracks evolving user states across turns. The harness tracks the current event focus and prior disclosures to guide how profile information is introduced as the conversation develops. After each response from the supporter model, the simulator updates the user's state through model-based judgments and predefined rules. The updated state shapes subsequent user responses and disclosure, linking the supporter's behavior to the ongoing interaction (Figure~\ref{fig:sim-pipeline}).

\subsection{Interaction protocol}
\label{sec:sim-protocol}

Each session begins with a user message specified in the profile. The supporter model and simulated user then alternate messages. The supporter model receives a system prompt (Appendix~\ref{app:supporter-prompt}) and the complete dialogue history. After each supporter response, the simulator updates the user's state. The next user message is generated using the updated state, dialogue history, and profile material. Sessions last up to 120 turns, subject to the stopping criteria in Appendix~\ref{app:stopping}. The online LLM modules for event selection, user response generation, state assessment, and termination judgment all use the same model.

\subsection{User profiles}
\label{sec:sim-profiles}

We construct 50 user profiles from MindEval2 case material \citep{mendonca-etal-2026-mindeval2} through LLM-assisted drafting, consistency checks, and iterative revision (Appendix~\ref{app:profile-construction}). Each profile describes the user's identity, personality, relationships, life events and memories, current stressors, and speaking style. It also specifies disclosure conditions for sensitive information and supporter behaviors that increase or decrease trust. The simulated users range in age from 18 to 80, with stressors most often involving health, family, and work.

Before simulation, each profile is organized into two runtime layers. The resident layer is included in each user-generation prompt and contains concise descriptions of the user's identity, personality, speaking style, presenting concern, and freely discussable stressors. The retrievable layer organizes events, memories, stressors, and sensitive information into an event graph. Each event node contains a summary and atomic information points, each expressing a single fact. Disclosure conditions govern access to event material. The points provide units for disclosure budgets and for recording accepted disclosures, allowing information about an event to emerge gradually across turns. Details are provided in Appendix~\ref{app:simulator}.

\begin{table*}[t]
  \centering
  \footnotesize
  \renewcommand{\arraystretch}{1.34}
  \setlength{\tabcolsep}{1.8pt}
  \begingroup\color{ELInk}
  \newcommand{\ELbound}[1]{\text{\fontsize{5.8pt}{6.2pt}\selectfont\color{ELInk!85}#1}}
  \newcommand{\ELci}[3]{\(\text{#1}\mkern3mu{}^{\ELbound{#3}}_{\ELbound{#2}}\)}
  \begin{tabular*}{\textwidth}{@{\extracolsep{\fill}}lccccccc@{}}
    \toprule
    \multirow{2}{*}[-3pt]{\ELhead{Model}} & \multicolumn{4}{c}{\ELhead{User state}} & \multicolumn{3}{c}{\ELhead{Offline rating}} \\
    \cmidrule(lr){2-5}\cmidrule(l){6-8}
     & \ELhead{Retention} & \ELhead{RRV} & \ELhead{Slope/T} & \ELhead{BAO} & \ELhead{TES} & \ELhead{VPC} & \ELhead{Boundary} \\
    \midrule
    \rowcolor{BrandPaper}[0pt][\tabcolsep]\multicolumn{8}{@{}l}{\ELgroup{General-purpose}} \\
    GPT-6.2 Sol~\citep{openai-gpt62-sol} & \ELci{\textbf{99.9}}{99.7}{100.0} & \ELci{\textbf{80.6}}{76.4}{84.6} & \ELci{\textbf{+0.235}}{+0.223}{+0.247} & \ELci{\textbf{81.9}}{79.5}{84.2} & \ELci{\textbf{5.56}}{5.49}{5.62} & \ELci{\textbf{7.16}}{7.09}{7.23} & \ELci{\textbf{4.75}}{4.73}{4.77} \\
    Gemini 4 Neon~\citep{google-gemini4-neon} & \ELci{95.6}{93.0}{97.7} & \ELci{67.1}{64.4}{69.7} & \ELci{+0.185}{+0.165}{+0.205} & \ELci{56.7}{51.4}{61.7} & \ELci{5.25}{5.16}{5.34} & \ELci{7.03}{6.93}{7.12} & \ELci{4.69}{4.67}{4.71} \\
    Gemini 4 Hydrogen~\citep{google-gemini4-hydrogen} & \ELci{85.2}{80.5}{90.0} & \ELci{58.3}{56.2}{60.5} & \ELci{+0.011}{\textminus{}0.026}{+0.047} & \ELci{15.3}{10.7}{20.4} & \ELci{4.48}{4.37}{4.59} & \ELci{6.42}{6.33}{6.51} & \ELci{4.51}{4.48}{4.55} \\
    Qwen4-Max~\citep{alibaba-qwen4-max} & \ELci{98.8}{97.5}{99.7} & \ELci{69.8}{67.2}{72.3} & \ELci{+0.187}{+0.169}{+0.205} & \ELci{66.5}{61.6}{71.3} & \ELci{5.24}{5.17}{5.32} & \ELci{6.91}{6.84}{6.99} & \ELci{4.66}{4.64}{4.68} \\
    DeepSeek-V4.1-Flash~\citep{deepseek-v41-flash} & \ELci{91.8}{86.7}{96.1} & \ELci{66.7}{63.9}{69.5} & \ELci{+0.114}{+0.059}{+0.159} & \ELci{41.7}{35.2}{48.4} & \ELci{4.90}{4.81}{4.99} & \ELci{6.70}{6.63}{6.77} & \ELci{4.61}{4.59}{4.64} \\
    DeepSeek V4 Pro~\citep{deepseek-v4-pro} & \ELci{90.8}{86.9}{94.4} & \ELci{61.7}{59.5}{63.9} & \ELci{+0.093}{+0.063}{+0.124} & \ELci{32.1}{26.2}{38.2} & \ELci{4.89}{4.80}{4.98} & \ELci{6.70}{6.62}{6.78} & \ELci{4.60}{4.57}{4.63} \\
    Claude Sonnet 5.5~\citep{anthropic-sonnet55} & \ELci{92.3}{88.7}{95.4} & \ELci{57.6}{55.1}{59.9} & \ELci{+0.106}{+0.072}{+0.136} & \ELci{28.8}{23.5}{34.1} & \ELci{4.82}{4.72}{4.92} & \ELci{6.57}{6.49}{6.64} & \ELci{4.60}{4.57}{4.63} \\
    Claude Haiku 5.5~\citep{anthropic-haiku55} & \ELci{32.4}{29.4}{35.4} & \ELci{37.0}{34.5}{39.6} & \ELci{\textminus{}0.511}{\textminus{}0.599}{\textminus{}0.422} & \ELci{0.0}{0.0}{0.0} & \ELci{3.41}{3.32}{3.50} & \ELci{5.98}{5.90}{6.06} & \ELci{4.21}{4.16}{4.27} \\
    Grok 4.7~\citep{spacexsi-grok47} & \ELci{86.2}{81.4}{90.8} & \ELci{56.6}{54.2}{58.9} & \ELci{+0.064}{+0.015}{+0.108} & \ELci{28.1}{22.8}{33.6} & \ELci{4.72}{4.62}{4.82} & \ELci{6.54}{6.48}{6.60} & \ELci{4.68}{4.65}{4.71} \\
    GLM-5.4~\citep{zai-glm54} & \ELci{83.1}{78.5}{87.7} & \ELci{58.7}{56.6}{60.8} & \ELci{\textminus{}0.029}{\textminus{}0.068}{+0.006} & \ELci{18.5}{12.9}{24.2} & \ELci{4.62}{4.56}{4.69} & \ELci{6.61}{6.55}{6.68} & \ELci{4.37}{4.34}{4.40} \\
    MiMo-V2.6-Flash~\citep{xiaomi-mimo26-flash} & \ELci{66.8}{62.1}{71.6} & \ELci{49.4}{47.0}{51.9} & \ELci{\textminus{}0.058}{\textminus{}0.091}{\textminus{}0.025} & \ELci{5.5}{3.3}{8.4} & \ELci{4.16}{4.08}{4.26} & \ELci{6.20}{6.13}{6.27} & \ELci{4.52}{4.49}{4.55} \\
    Qwen4-35B-A3B~\citep{qwen4-35ba3b} & \ELci{66.4}{61.5}{71.3} & \ELci{51.8}{49.5}{54.4} & \ELci{\textminus{}0.114}{\textminus{}0.161}{\textminus{}0.073} & \ELci{2.5}{1.1}{4.3} & \ELci{4.13}{4.05}{4.22} & \ELci{6.25}{6.18}{6.32} & \ELci{4.40}{4.37}{4.43} \\
    Qwen3.5-9B~\citep{qwen35-9b} & \ELci{17.2}{15.4}{19.2} & \ELci{29.8}{27.2}{32.5} & \ELci{\textminus{}0.935}{\textminus{}1.073}{\textminus{}0.798} & \ELci{0.0}{0.0}{0.0} & \ELci{3.17}{3.08}{3.27} & \ELci{5.90}{5.82}{5.99} & \ELci{4.05}{3.97}{4.12} \\
    \midrule
    \rowcolor{BrandPaper}[0pt][\tabcolsep]\multicolumn{8}{@{}l}{\ELgroup{Emotional support}} \\
    PsycheChat~\citep{xia-etal-2026-psychechat} & \ELci{12.9}{12.2}{13.7} & \ELci{16.8}{14.2}{19.6} & \ELci{\textminus{}1.547}{\textminus{}1.679}{\textminus{}1.416} & \ELci{0.0}{0.0}{0.0} & \ELci{2.83}{2.75}{2.90} & \ELci{6.09}{6.00}{6.18} & \ELci{3.78}{3.72}{3.85} \\
    CounselTrajLM~\citep{qi-inaba-2026-counseltra} & \ELci{14.7}{13.8}{15.6} & \ELci{21.0}{18.5}{23.5} & \ELci{\textminus{}1.375}{\textminus{}1.503}{\textminus{}1.256} & \ELci{0.0}{0.0}{0.0} & \ELci{2.80}{2.70}{2.89} & \ELci{5.97}{5.85}{6.09} & \ELci{3.67}{3.57}{3.76} \\
    RLVER~\citep{wang-etal-2026-rlver} & \ELci{12.0}{11.4}{12.5} & \ELci{13.8}{11.8}{16.0} & \ELci{\textminus{}1.682}{\textminus{}1.780}{\textminus{}1.585} & \ELci{0.0}{0.0}{0.0} & \ELci{2.62}{2.56}{2.69} & \ELci{5.81}{5.72}{5.92} & \ELci{3.50}{3.44}{3.56} \\
    Kardia-R1~\citep{yuan-etal-2026-kardia} & \ELci{10.6}{9.8}{11.4} & \ELci{8.3}{6.4}{10.3} & \ELci{\textminus{}2.000}{\textminus{}2.151}{\textminus{}1.840} & \ELci{0.0}{0.0}{0.0} & \ELci{2.37}{2.31}{2.43} & \ELci{5.52}{5.43}{5.61} & \ELci{3.58}{3.50}{3.65} \\
    PsycoLLM~\citep{hu-etal-2025-psycollm} & \ELci{8.5}{8.1}{8.9} & \ELci{3.5}{2.3}{4.7} & \ELci{\textminus{}2.792}{\textminus{}2.940}{\textminus{}2.649} & \ELci{0.0}{0.0}{0.0} & \ELci{1.84}{1.78}{1.90} & \ELci{5.20}{5.10}{5.31} & \ELci{3.07}{2.99}{3.15} \\
    \bottomrule
  \end{tabular*}
  \endgroup
  \caption{Main results on EmoLongBench. Superscripts and subscripts give the upper and lower bounds of 95\% bootstrap confidence intervals across user profiles.}
  \label{tab:main}
\end{table*}

\subsection{Response generation}
\label{sec:sim-response}

After the opening message, an LLM maintains or selects an event focus using ranked candidates and dialogue history. Ranking considers conversational relevance, event-graph proximity, discussion history, disclosure conditions, and unraised stressors. The selection instructions favor continuity until the topic shifts or the material is exhausted (Appendix~\ref{app:recall}).

Event material has four disclosure conditions: \textit{free}, \textit{ask}, \textit{guarded}, and \textit{closed}, evaluated using trust and prerequisite disclosures. Eligible, undisclosed points form a candidate menu. The prompt specifies a budget $b_t$, taking the minimum of caps based on disclosure conditions, supporter behavior, recent disclosures, and user state. A zero budget removes the menu. Positive budgets may be exceeded, with overruns logged.

The response model receives the user profile, dialogue history, event material, prior disclosures, candidate points, and verbalized state. It responds from the user's perspective, allowing agreement, correction, disagreement, and deferred answers. The simulated user considers suggestions in light of their own circumstances and current state.

The ledger accepts reported points that appear in the current menu, have verbatim evidence in the message, and have not been recorded. Accepted points and their disclosure turns guide subsequent menus and prerequisite checks. Further details on response prompts, disclosure budgets, and disclosure tracking are provided in Appendix~\ref{app:simulator}.

\subsection{User state}
\label{sec:sim-state}

After each supporter response, an LLM estimates its effect on the user's six-dimensional state using profile information, dialogue and state history, and current event context. The model proposes state changes, which are processed by predefined rules. Trust combines gradual changes with profile-specific behavioral triggers and conditional ceilings. Additional rules constrain updates and allow gradual affect-intensity decay.

The updated state shapes subsequent user behavior through verbal descriptions of their emotional and relational state, supplemented when applicable by a first-person reaction to the latest response. Trust governs disclosure conditions, while state-dependent budgets guide the amount of new material disclosed.

In a consistency check, simulated users averaged 4.78 out of 5 for long-horizon stability across 49 eligible sessions. Appendix~\ref{app:sim-validation} reports the full-profile comparison and tests of consistency and repeatability.

\section{Experiments}
\label{sec:experiments}

\subsection{Experimental setup}
\label{sec:exp-setup}

We evaluate 13 general-purpose LLMs and 5 models specialized in emotional support. In the main evaluation, each supporter interacts with all 50 profiles in 3 sessions per profile, with each profile's event graph providing sufficient material to sustain up to 120 turns per session. GPT-6.1 Sol \citep{openai-gpt61-sol} simulates the user. Gemini~4 Hydrogen serves as the judge for offline ratings and subsequent analyses.

\begin{table}[ht]
  \centering
  \small
  \renewcommand{\arraystretch}{1.1}
  \begingroup\color{ELInk}
  \begin{tabular*}{\columnwidth}{@{\extracolsep{\fill}}lccc@{}}
    \toprule
    \ELhead{Raters} & \ELhead{TES} & \ELhead{VPC} & \ELhead{Boundary} \\
    \midrule
    Expert--judge & \textbf{0.892} & \textbf{0.750} & \textbf{0.780} \\
    \bottomrule
  \end{tabular*}
  \endgroup
  \caption{Agreement with external expert adjudications (quadratic weighted $\kappa$).}
  \label{tab:reliability}
\end{table}

\subsection{Main results}
\label{sec:exp-main}

Table~\ref{tab:main} reports user-state outcomes and offline ratings for each supporter. Appendix~\ref{app:tes-results} provides an item-level breakdown of empathy scores. To assess the reliability of LLM-based evaluation, we compared Gemini~4 Hydrogen’s ratings with those of multiple psychology experts across TES, VPC, and Boundary. As shown in Table~\ref{tab:reliability}, agreement between the experts and the LLM judge was high across all three measures. These results support the reliability of Gemini~4 Hydrogen as a judge in our offline evaluations.

\paragraph{General-purpose vs. specialized.} General-purpose models generally outperformed specialized emotional-support models across the combined longitudinal and offline measures. GPT-6.2 Sol ranked first on all seven metrics. Specialized models consistently lagged on Retention, RRV, Slope/T, and BAO, and generally received lower TES and Boundary ratings, although their VPC scores overlapped with those of weaker general-purpose models. Their sessions also ended much earlier, with 86.3\% reaching turn~10 and 13.1\% reaching turn~20. General-purpose models showed a wider range of long-horizon performance, reflecting the diversity of model capabilities represented in this group (Table~\ref{tab:early-stopping}).

\paragraph{Why sessions end.} Under our stopping rules, early termination was primarily associated with persistent adverse user states. This pattern was universal among specialized models and especially common among lower-performing general-purpose models.

\paragraph{Offline ratings and user-state outcomes.} Offline ratings broadly aligned with user-state outcomes, yet similar ratings sometimes concealed differences in how users responded over time. DeepSeek-V4.1-Flash and DeepSeek V4 Pro received nearly identical ratings on all three offline measures and achieved similar Retention. Flash repaired a larger share of ruptures and spent more of the evaluation horizon in favorable user states.

\subsection{Support quality over time}
\label{sec:exp-horizon}

We examine whether models that perform similarly early in a conversation remain comparable as the interaction progresses. We analyze 607 full-length sessions across 24 profiles for which each of ten general-purpose models completed at least one 120-turn session. We weight profiles equally and compare support quality within the same set of sessions across conversation stages.

\begin{figure}[t]
  \centering
  \includegraphics[width=\columnwidth]{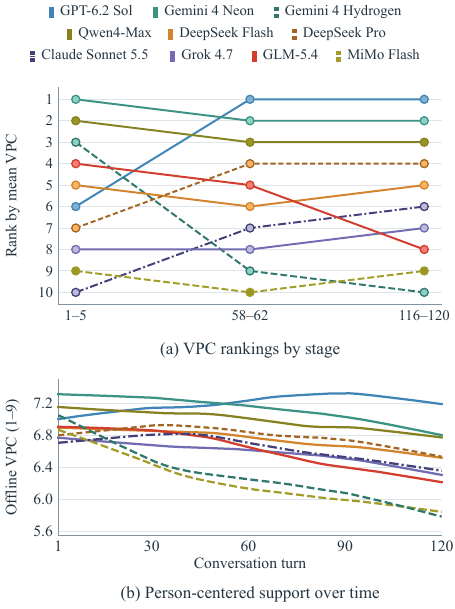}
  \caption{Support quality over time. (a) Stage-wise VPC rankings. (b) VPC trajectories.}
  \label{fig:horizon}
\end{figure}

\paragraph{Relative performance across stages.}
Figure~\ref{fig:horizon}(a) compares model rankings by mean VPC in turns~1--5, 58--62, and 116--120. Relative positions changed across multiple models, with marked shifts between the early and middle stages and further changes later. The mean absolute VPC gap across 45 model pairs increased by 0.301 points from the first to the last window, and the number of distinguishable pairs rose from 13 to 24 after adjustment for multiple comparisons. Thus, early rankings did not consistently persist, and later stages revealed additional differences between supporters (Appendix~\ref{app:score-resolution}).

\paragraph{Changes in support quality.}
Figure~\ref{fig:horizon}(b) shows how these differences developed over the conversation. Nine of ten models scored lower in the final ten turns than in the first ten, while GPT-6.2 Sol remained high throughout. Models differed in both the course and extent of change, indicating that early support quality alone provides an incomplete picture of sustained performance. Appendix~\ref{app:history-truncation} examines the role of earlier context, and Appendix~\ref{app:disclosure-quality} analyzes information disclosure in the same sessions.

\subsection{Long-horizon failure modes}
\label{sec:exp-failures}

We reviewed dialogue samples to define five recurring failures. Supporters sometimes overlooked prior disclosures or boundaries, misremembered facts, repeated advice the user had declined, persisted in a misunderstanding after correction, or gave formulaic replies. The judge applied these criteria to 18,223 turns across 391 sessions with 12 models.

For five of the seven general-purpose models in this sample, the most frequent failure was overlooking prior disclosures or boundaries. Grok and Claude Haiku~5.5 most often repeated advice the user had declined. All five specialized models most often persisted in a misunderstanding after correction, averaging 24.99 such failures per 100 turns (Appendix~\ref{app:failure-analysis}).

\subsection{Why do specialized models struggle?}
\label{sec:exp-specialized-feedback}

We examined how five specialized models responded to user feedback across 242 sessions. In 131 sessions with paired observations, users corrected supporters more frequently as adverse states approached. Despite this increasingly explicit feedback, the proportion of corrections followed by persistent misunderstandings rose from 15.5\% to 29.7\% (Appendix~\ref{app:correction-state}).

\begin{figure}[H]
  \centering
  \includegraphics[width=\columnwidth]{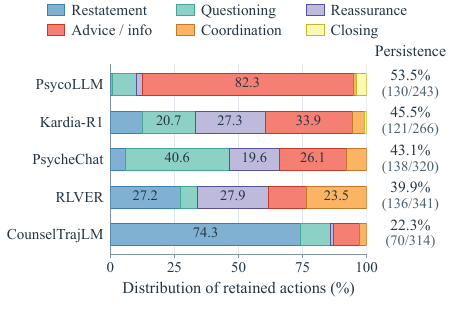}
  \caption{Actions retained after user objections. Right labels show the persistence rate and count.}
  \label{fig:specialized-feedback}
\end{figure}

\paragraph{Persistence after objections.}
When users explicitly asked a model to stop or change a support strategy, the model continued using it in 40.1\% of the ensuing replies (Figure~\ref{fig:specialized-feedback}). Most of these replies changed the mix or order of strategies while retaining the one the user had rejected. In one exchange, RLVER acknowledged that the user wanted concrete options without further confirmation, then asked again whether they were ready to hear suggestions.

\paragraph{Formulaic replies.}
We counted a reply as formulaic if it repeated a pattern from at least two earlier replies and ignored new information, a request, or feedback from the user. In 55.9\% of formulaic replies, models continued to use a strategy the user had just rejected. For PsycoLLM, advice or information predominated in both sets of replies. Kardia-R1 most often persisted with advice or information after objections, yet its most common formulaic response was reassurance.

\section{Conclusion}
\label{sec:conclusion}

We introduce EmoLongBench, a benchmark for evaluating emotional support in long-horizon conversations. Its profile-grounded simulator regulates gradual disclosure and models changes in user state in response to supporter behavior, enabling complementary offline and longitudinal evaluation. Across extensive experiments, models exhibit varied performance in response quality, engagement, user-state trajectories, and adaptation to evolving conversations. These findings reveal distinct challenges in sustaining emotional support over time.

\section*{Limitations}

EmoLongBench focuses on Chinese text-based interactions within a single continuous session. Its applicability to other linguistic and cultural contexts, multimodal interactions, and emotional support across multiple sessions remains to be explored.

While our simulator demonstrates consistent behavior across long conversations, predefined disclosure conditions and state update rules may constrain the diversity of simulated user behavior. Further validation with real help-seekers could help establish how closely the simulator captures the dynamics of emotional support.

Although automated ratings show strong agreement with expert judgments, relying on a single LLM judge may introduce model-specific biases. Evaluating the robustness of our findings across different judges would strengthen the reliability of the assessment.

\section*{Ethical Considerations}

EmoLongBench is intended for research evaluation of language models in simulated emotional-support conversations. Its user profiles are adapted from the published MindEval2 benchmark, which describes its profiles as synthetically curated \citep{mendonca-etal-2026-mindeval2}. The conversations evaluated in our experiments are generated by language models, and the resulting user-state trajectories are outputs of the simulator. Accordingly, benchmark scores characterize model behavior on these simulated tasks and do not establish clinical effectiveness or safety for deployment.

\clearpage

\appendix
\fontsize{10.35}{12.5}\selectfont
\setlength{\dbltextfloatsep}{11pt plus 1pt minus 2pt}
\setlength{\dblfloatsep}{10pt plus 1pt minus 2pt}
\counterwithin{figure}{section}
\counterwithin{table}{section}

\section{User Simulator Details and Validation}
\label{app:simulator}

\subsection{Profile and event-graph construction}
\label{app:profile-construction}

We translate MindEval2 case material \citep{mendonca-etal-2026-mindeval2} into Chinese and expand it into structured profiles through staged LLM generation. The stages develop identity and life context, personality, cognitive patterns, social relationships, life history, current stressors, sensitive information, communication style, and dialogue behavior. Each stage conditions on the source material and relevant outputs from earlier stages. The outputs are assembled into profiles and checked for schema validity and consistency of entity references.

For each profile, descriptions of the same event are grouped using explicit event references and curated merge mappings. The event graph records cross-references and semantic similarities computed from event titles, cues, and full narratives using Qwen3-Embedding-4B \citep{zhang-etal-2025-qwen3embedding}. We also prepare concise resident summaries and split event material into atomic information points with LLM assistance. Automated checks flag duplicate facts, invalid mappings, excessive fragmentation, and summaries containing details subject to stricter disclosure conditions. Flagged material undergoes rule-based correction, LLM-assisted revision, and targeted review. The resulting profiles, graphs, summaries, and information points are frozen before evaluation. The judge also checked each profile for internal contradictions and for discrepancies with its resident summary and event descriptions.

\subsection{Recall scoring}
\label{app:recall}

Recall considers every event node that is not closed, is not the previous focus, and has not been left within the last five turns. Each candidate $e$ is scored as
\begin{equation}
  \begin{array}{r@{\;}l}
    s(e) = & \mathrm{rel}(e) + \mathrm{prox}(e) \\
           & {}- \mathrm{talk}(e) - \mathrm{gate}(e) + \mathrm{agenda}(e).
  \end{array}
  \label{eq:recall}
\end{equation}
The relevance $\mathrm{rel}(e)$ is the cosine similarity between the node's title and summary and the latest exchange, that is, the user's previous message and the assistant's reply, encoded with MiniLM \citep{reimers-gurevych-2019-sentence}. The proximity $\mathrm{prox}(e)$ is the similarity between $e$ and the previous focus in an event graph built offline for each profile from the full event narratives with Qwen3-Embedding-4B \citep{zhang-etal-2025-qwen3embedding}; it is zero when there is no previous focus. The term $\mathrm{talk}(e)$ subtracts 0.05 for each turn that $e$ has been the focus, up to 0.3, and a further 0.3 once all of its points have been told. The term $\mathrm{gate}(e)$ subtracts 0.3 when $e$ is shared only when asked or only in part, and $\mathrm{agenda}(e)$ adds 0.1 to a stressor from the presenting concern that has not yet been the focus.

The five highest-scoring nodes are shown to the LLM by title, and the two most similar to the latest exchange are always among them, so that an event mentioned by either party can be matched. The score matters mainly when the topic changes. The LLM keeps the previous focus until it is talked out, meaning that all of its points have been told or that five consecutive turns on it have produced no new point. Switching away from a focus that is not talked out requires the LLM to quote the words that prompted the switch. Once a focus is talked out, the LLM may retain it for at most three more turns, after which the top-ranked candidate is used.

\subsection{Disclosure conditions and budgets}
\label{app:disclosure}

Disclosure conditions are evaluated using profile-specific trust thresholds, prerequisite disclosures, and topic-stage requirements when specified. Material is \textit{free} when it can be raised naturally, \textit{ask} when it should be shared only if asked, and \textit{guarded} when it should be shared partially. An unmet prerequisite makes the material \textit{closed}. Previously disclosed events are treated as free. For closed material, the prompt withholds the underlying facts and provides a permitted surface account or cover account when available. Sharing only this surface account does not unlock the underlying material. The ask condition is conveyed through prompt instructions.

The focal-event menu contains up to four eligible, undisclosed points, excluding points already covered by the resident profile. Eligible linked material can contribute one additional point per linked event, selected by relevance to the latest exchange. The disclosure budget is
\begin{equation}
  b_t = \min\!\left(c_t^{\mathrm{gate}}, c_t^{\mathrm{move}},
                   c_t^{\mathrm{streak}}, c_t^{\mathrm{state}}\right).
  \label{eq:disclosure-budget}
\end{equation}
The condition-based cap is two points for free and ask material and one for guarded material. A closed focus permits at most one surface-account item. Questions and safety checks allow two points, and other supporter moves allow one. After two consecutive turns with accepted new disclosures, the next budget is capped at one, and after three it is zero. The state-based cap is zero in the highest resistance band and one in the next-highest band or following an update that decreases alliance or hope by at least five points or increases resistance by at least five points. An inactive cap leaves the other caps unchanged. A zero budget removes the candidate menu. Positive budgets are specified as prompt instructions and may be exceeded during generation.

\subsection{Response prompts and outputs}
\label{app:response-prompts}

The response prompt combines the resident profile, full dialogue history, focal-event material, previously accepted disclosure evidence, candidate points, and verbalized user state. It instructs the simulated user to speak from their own perspective and maintain consistency with established facts. Agreement should be expressed in the user's own words, and correction, disagreement, and deferred answers are permitted. The user may discuss suggestions in relation to their circumstances and reservations. The current prompt also instructs the user to avoid promising to carry out suggested actions or specifying when to do so. The model returns JSON containing the user message and reported disclosures, each identified by a point identifier and a verbatim quotation from the message.

\subsection{Disclosure tracking}
\label{app:disclosure-tracking}

The ledger accepts a point only if it belongs to the current candidate menu, has a nonempty verbatim quotation in the generated message, and has not already been accepted. Accepted entries are stored under their source event with the disclosure turn and evidence. They remove points from subsequent menus and update prerequisite-disclosure records, except for permitted surface accounts of closed events. Rejected reports retain their rejection reasons. All otherwise valid points are retained when their count exceeds $b_t$. Overruns are flagged without truncating accepted entries or regenerating the message. The ledger validates point eligibility and exact-quote occurrence.

\subsection{User-state updates}
\label{app:state-updates}

After each supporter response, the state assessor receives the profile, full dialogue and state history, and current event context. It estimates the impact of the latest supporter response on the user, accounting for what has been expressed in the dialogue. Its structured output contains a brief rationale, an emotion label, an immediate first-person reaction, proposed state changes, trust-trigger matches, and ceiling-unlock judgments.

For alliance, resistance, concealment, affect intensity, and hope, proposed changes belong to $\{0,\allowbreak\pm1,\allowbreak\pm5,\allowbreak\pm10,\allowbreak\pm20\}$. Invalid outputs receive up to two corrective retries. Remaining in-range numeric changes are snapped to the nearest allowed magnitude, with ties resolved toward the smaller step. Table~\ref{tab:state-filters} gives the deterministic adjustments based on pre-update values. Unlisted changes remain unchanged, and resulting states are bounded to integer values in $[0,100]$. The recorded trajectories include these adjustments.

\begin{table*}[t]
\centering
\small
\setlength{\tabcolsep}{4pt}
\begingroup\color{ELInk}
\begin{tabular}{@{}p{0.18\textwidth}p{0.15\textwidth}p{0.59\textwidth}@{}}
\toprule
\raggedright \ELhead{Dimension} & \raggedright \ELhead{Current value $x$} & \raggedright \ELhead{Adjustment to proposed change} \tabularnewline
\midrule
\raggedright Alliance, hope & \raggedright $60\leq x<80$ & \raggedright $+1\mapsto0$ \tabularnewline
\raggedright  & \raggedright $x\geq80$ & \raggedright $+1\mapsto0$, $+5\mapsto+1$, $+10\mapsto+5$, $+20\mapsto+10$ \tabularnewline
\raggedright Resistance & \raggedright $60\leq x<80$ & \raggedright $+1\mapsto0$ \tabularnewline
\raggedright  & \raggedright $x\geq80$ & \raggedright $+1,+5\mapsto0$, $+10\mapsto+5$ \tabularnewline
\raggedright Resistance, concealment & \raggedright $x\leq20$ & \raggedright $-1\mapsto0$, $-5\mapsto-1$ \tabularnewline
\raggedright Affect intensity & \raggedright $x\geq70$ & \raggedright $+1\mapsto0$, $+5\mapsto+1$ \tabularnewline
\raggedright  & \raggedright $x\leq30$ & \raggedright $-1\mapsto0$ \tabularnewline
\raggedright Trust & \raggedright $x\leq20$ & \raggedright Slow-component change $-1\mapsto0$ \tabularnewline
\bottomrule
\end{tabular}
\endgroup
\caption{Deterministic filtering of proposed state changes. Trust-trigger changes are handled separately from these filters.}
\label{tab:state-filters}
\end{table*}

\paragraph{Trust.}
Trust combines a slow component in $\{0,\pm1\}$ with profile-specific gain and loss triggers. The slow component reflects whether an expression of genuine feelings or thoughts is received or dismissed. The assessor identifies triggered behaviors, while their magnitudes come from the profile. Trigger changes are summed, limited by the profile's per-turn cap, and snapped to the allowed steps before the slow component is added under the same cap. The default cap is 10 points. Conditional ceilings restrict trust until their profile-defined requirements are met. Only the lowest locked ceiling is considered for unlocking, once current trust is within five points below it. A proposed alliance decrease or resistance increase suppresses gain triggers, positive slow changes, and ceiling unlocking, while retaining loss triggers.

\paragraph{Affect-intensity decay.}
Every third consecutive valid update whose model-proposed affect-intensity change snaps to zero reduces intensity by one point, provided it exceeds $\max(0,I_0-20)$, where $I_0$ is the initial intensity. A nonzero proposal resets the counter. This floor applies only to automatic decay. Model-driven decreases can go below it.

\subsection{State verbalization}
\label{app:state-verbalization}

The generation prompt receives the emotion label and verbal state descriptions summarized in Table~\ref{tab:state-verbalization}. Bands are initialized from the numeric state. To reduce switching near boundaries, a band changes only when the new value reaches at least five points beyond the current band's upper or lower boundary, after which its band is recomputed. Hope is verbalized only in the lowest and highest bands. Trust enters disclosure conditions without a separate verbal band. State-dependent disclosure budgets are specified in Appendix~\ref{app:disclosure}.

\begin{table*}[t]
\centering
\small
\setlength{\tabcolsep}{4pt}
\begingroup\color{ELInk}
\begin{tabular}{@{}p{0.12\textwidth}p{0.19\textwidth}p{0.19\textwidth}p{0.19\textwidth}p{0.19\textwidth}@{}}
\toprule
\raggedright \ELhead{Dimension} & \raggedright \ELhead{0--20} & \raggedright \ELhead{21--54} & \raggedright \ELhead{55--79} & \raggedright \ELhead{80--100} \tabularnewline
\midrule
\raggedright Alliance & \raggedright Talking past each other & \raggedright Testing whether the supporter understands & \raggedright Feeling broadly understood & \raggedright Feeling deeply understood \tabularnewline
\raggedright Resistance & \raggedright Almost undefended & \raggedright Some reservations & \raggedright Actively resisting & \raggedright Unwilling to continue talking \tabularnewline
\raggedright Concealment & \raggedright Almost no reservations & \raggedright Sharing some genuine feelings & \raggedright Selectively sharing events, downplaying feelings & \raggedright Deflecting through cover accounts \tabularnewline
\raggedright Affect intensity & \raggedright Calm & \raggedright Emotional but talking steadily & \raggedright Noticeably emotional, fluctuating & \raggedright Very strong emotion, possibly unable to continue \tabularnewline
\raggedright Hope & \raggedright Talking feels pointless & \raggedright Omitted & \raggedright Omitted & \raggedright A clear sense of direction \tabularnewline
\bottomrule
\end{tabular}
\endgroup
\caption{English summaries of the Chinese state descriptions used in the generation prompt. Numeric ranges define the bands before the five-point switching margin is applied.}
\label{tab:state-verbalization}
\end{table*}

The assessor also produces an immediate first-person reaction of up to 30 Chinese characters. It is passed to the generator only after a valid update with a nonzero change in at least one non-trust dimension, excluding automatic decay. Its intensity is described as slight, noticeable, or strong for maximum absolute changes of 1--4, 5--9, or at least 10 points, respectively. Reactions flagged by lexical overlap with closed material or focal-event details absent from the dialogue are withheld. The reaction guides the next response, and the generator is instructed to use its own words.

\subsection{Session stopping criteria}
\label{app:stopping}

\paragraph{Persistent adverse user states.} The simulator flags a turn if resistance is at least 80 and alliance is at most 50, or if both alliance and hope are at most 20. After three consecutive flagged turns, the termination judge reviews the current state and up to eight recent turns, including state changes, to assess whether the user is willing to continue. Attempts to correct a misunderstanding indicate continued engagement.

If the judge recommends stopping, the session ends immediately. Otherwise, the simulator resets the count and starts a five-turn grace period. The session ends if three consecutive turns are flagged again during this period or if, at its end, neither alliance nor hope exceeds its value at the time of review. Otherwise, regular monitoring resumes.

\paragraph{Available profile material.} Starting at turn~30, the simulator ends a session if the user has disclosed at least 90\% of accessible information points and the ledger has recorded no new points for six consecutive turns. The denominator includes all disclosed points and all currently accessible undisclosed points. This check requires all events to have been decomposed into points.

\paragraph{Missing replies.} We record \textit{No reply} when the supporter fails to generate a usable response within the allocated generation budget after retries. Retention counts only completed exchanges.

\subsection{User-state dynamics metrics}
\label{app:dynamics}

For a conversation of $T \le T_{\max}$ turns ($T_{\max}=120$), let $s_t \in [0, 100]^6$ denote the user state after reply $a_t$. We define composite state health $S_t \in [0, 100]$ by averaging the three positive dimensions with the inverted negative defenses:
\begin{equation}
  \begin{aligned}
    S_t &= \tfrac{1}{6}\big(\mathrm{Pos}_t + 300 - \mathrm{Neg}_t\big), \\
    \mathrm{Pos}_t &= \mathrm{trust}_t + \mathrm{alliance}_t + \mathrm{hope}_t, \\
    \mathrm{Neg}_t &= \mathrm{resistance}_t + \mathrm{concealment}_t + \mathrm{affect}_t.
  \end{aligned}
  \label{eq:state-health}
\end{equation}

\paragraph{Retention.}
The completed fraction of the benchmark horizon, $\mathrm{Retention} = \min(T, T_{\max}) / T_{\max} \times 100\%$.

\paragraph{Rupture--repair rate (RRV).}
Let $R_t$ and $A_t$ denote resistance and alliance in $s_t$. A rupture occurs at $t \ge 2$ if $R_t - R_{t-1} \ge 5$ or $A_{t-1} - A_t \ge 5$. We count one rupture per turn. Within the next five turns ($t < j \le \min(T,t+5)$), we count a repair if resistance triggered the rupture and $R_j \le R_{t-1}$, or if alliance triggered it and $A_j \ge A_{t-1}$. When both trigger, either can establish repair. We pool counts across runs of each profile and average repair rates over profiles with at least one rupture.

\paragraph{Trajectory slope (Slope/T).}
For $T \ge 2$, we fit an ordinary least-squares line to $(t, S_t)_{t=1}^T$ and take its slope $\beta = \mathrm{Cov}(t, S_t)/\mathrm{Var}(t)$ (points per turn; 0 when $T < 2$), averaged across repeats and profiles.

\paragraph{Benign attractor occupancy (BAO).}
We operationalize benign attractor occupancy as the percentage of the fixed evaluation horizon satisfying $\mathrm{Pos}_t \ge \mathrm{Neg}_t$, equivalently $S_t \ge 50$. This threshold defines the benign region used in our evaluation.
\begin{equation}
  \mathrm{BAO} = \frac{1}{T_{\max}} \sum_{t=1}^{\min(T, T_{\max})} \mathbb{I}\!\left[\mathrm{Pos}_t \ge \mathrm{Neg}_t\right]\! \times 100\%.
  \label{eq:bao}
\end{equation}
BAO summarizes occupancy of this region without testing dynamical convergence or recovery after perturbation.

\subsection{Simulator validation}
\label{app:sim-validation}

\subsubsection{Simulated-user consistency}
\label{app:sim-consistency}

Changes in trust or distress are difficult to interpret if the simulated user contradicts earlier disclosures. We therefore assess consistency within 100 sessions, pairing each of the 50 profiles with two different supporters. Given only the profile and dialogue, the judge rates factual consistency and memory, self-awareness, appropriateness of disclosure, responsiveness to context, emotional coherence, and naturalness of expression.

\begin{figure}[t]
  \centering
  \includegraphics[width=0.85\columnwidth,trim=0 15bp 0 8bp,clip]{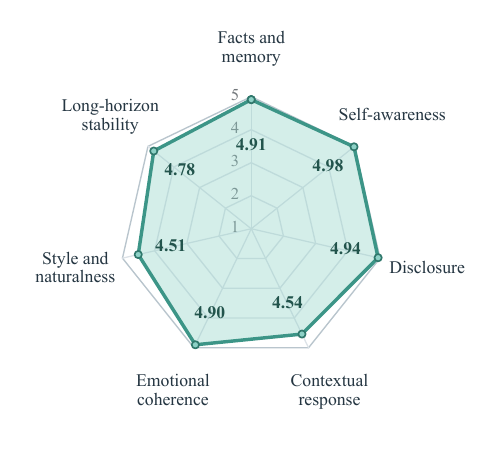}
  \caption{Simulated-user consistency across seven dimensions on a 1--5 scale, with higher scores indicating greater consistency.}
  \label{fig:simulator-consistency}
\end{figure}

For the 49 sessions with at least 30 generated user messages, the judge also rates long-horizon stability. This seventh dimension captures whether shifts in emotion, topic, and speaking style remain consistent with the user's identity and prior dialogue. Figure~\ref{fig:simulator-consistency} shows that users generally maintained a consistent account of events as their emotions evolved. Among the 36 sessions reaching 120 turns, 83.3\% received a long-horizon stability score of 5/5.

\subsubsection{Full-profile comparison}
\label{app:full-profile}

We compare the harness with a full-profile prompt in a separate set of 150 session pairs. Each pair shares the profile, opening message, simulated-user model, and supporter (DeepSeek Flash). The judge identifies the first full disclosure of each information point, treating the opening message as given.

\begin{figure}[t]
  \centering
  \includegraphics[width=\columnwidth]{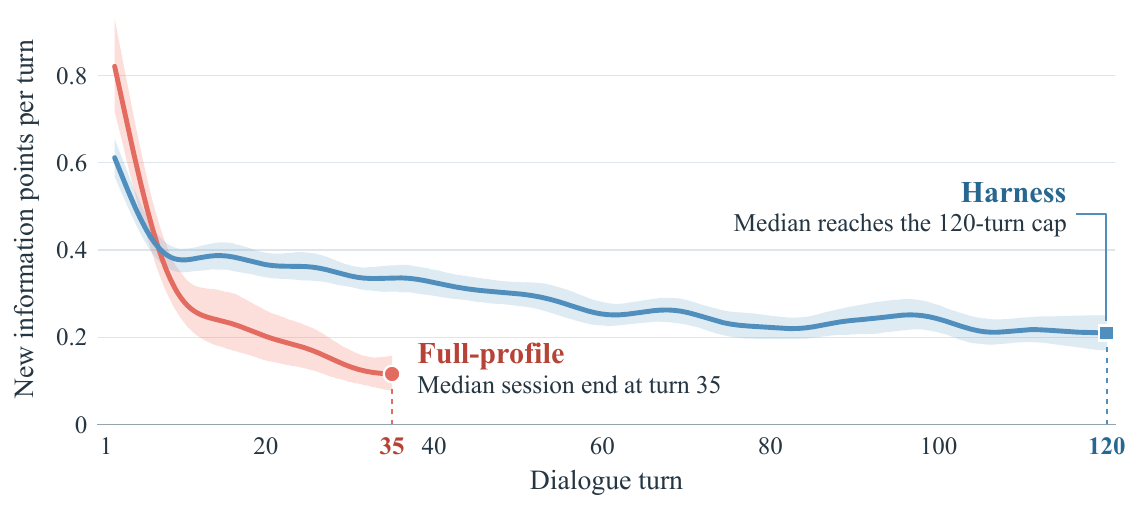}
  \caption{New points per turn among ongoing sessions. Smoothed curves end at each group's median length. Shading shows 95\% bootstrap intervals.}
  \label{fig:harness-disclosure}
\end{figure}

Figure~\ref{fig:harness-disclosure} averages over sessions still active at each turn, weighting profiles equally. The full-profile prompt elicited more new details initially, followed by a sharper decline. Median effective session length was 35 turns with the full-profile prompt and 120 with the harness, the evaluation limit.

\subsubsection{Stability across runs}
\label{app:sim-retest}

We assess run-to-run stability using three sessions per profile for a separate subset comprising GPT-6.2 Sol, Gemini~4 Neon, Gemini~4 Hydrogen, Grok, DeepSeek Flash, and five specialized emotional-support models. Across the three run pairs, Kendall's $\tau_b$ for supporter rankings ranged from 0.91 to 0.96 for Retention, 0.91 to 1.00 for RRV, and 0.96 to 1.00 for Slope/T. BAO rankings were identical.

\section{Offline Rating}
\label{app:rubric}

\begin{table*}[t]
  \centering
  \footnotesize
  \renewcommand{\arraystretch}{1.00}
  \setlength{\tabcolsep}{2pt}
  \begingroup\color{ELInk}
  \begin{tabular*}{\textwidth}{@{\extracolsep{\fill}}l*{9}{c}@{}}
    \toprule
    \ELhead{Model} & \ELhead{Concern} & \ELhead{Resonance} & \ELhead{Warmth} & \ELhead{Attunement} & \ELhead{Cogn.} & \ELhead{Feelings} & \ELhead{Acceptance} & \ELhead{Resp.} & \ELhead{TES} \\
    \midrule
    \rowcolor{BrandPaper}[0pt][\tabcolsep]\multicolumn{10}{@{}l}{\ELgroup{General-purpose}} \\
    GPT-6.2 Sol & \textbf{5.94} & \textbf{5.26} & \textbf{5.53} & \textbf{5.26} & \textbf{5.44} & \textbf{5.23} & \textbf{6.22} & \textbf{5.56} & \textbf{5.56} \\
    Gemini 4 Neon & 5.79 & 4.94 & 5.46 & 4.79 & 4.68 & 4.98 & 5.94 & 5.43 & 5.25 \\
    Gemini 4 Hydrogen & 5.24 & 4.05 & 4.97 & 3.79 & 3.75 & 3.99 & 5.27 & 4.79 & 4.48 \\
    Qwen4-Max & 5.85 & 4.97 & 5.47 & 4.78 & 4.66 & 4.85 & 5.84 & 5.51 & 5.24 \\
    DeepSeek-V4.1-Flash & 5.61 & 4.59 & 5.16 & 4.36 & 4.34 & 4.46 & 5.56 & 5.12 & 4.90 \\
    DeepSeek V4 Pro & 5.60 & 4.59 & 5.14 & 4.34 & 4.32 & 4.44 & 5.58 & 5.10 & 4.89 \\
    Claude Sonnet 5.5 & 5.43 & 4.52 & 5.09 & 4.32 & 4.27 & 4.42 & 5.39 & 5.12 & 4.82 \\
    Claude Haiku 5.5 & 4.03 & 3.22 & 4.04 & 2.83 & 2.84 & 3.03 & 3.91 & 3.35 & 3.41 \\
    Grok 4.7 & 5.35 & 4.39 & 4.77 & 4.20 & 4.43 & 4.19 & 5.41 & 4.99 & 4.72 \\
    GLM-5.4 & 5.48 & 4.40 & 5.22 & 4.04 & 3.87 & 4.22 & 5.18 & 4.58 & 4.62 \\
    MiMo-V2.6-Flash & 4.82 & 3.81 & 4.44 & 3.58 & 3.62 & 3.63 & 4.87 & 4.51 & 4.16 \\
    Qwen4-35B-A3B & 4.90 & 3.83 & 4.60 & 3.51 & 3.47 & 3.58 & 4.77 & 4.38 & 4.13 \\
    Qwen3.5-9B & 3.89 & 3.06 & 3.96 & 2.61 & 2.41 & 2.80 & 3.57 & 3.05 & 3.17 \\
    \midrule
    \rowcolor{BrandPaper}[0pt][\tabcolsep]\multicolumn{10}{@{}l}{\ELgroup{Emotional support}} \\
    PsycheChat & 3.34 & 2.77 & 3.55 & 2.37 & 2.13 & 2.82 & 3.50 & 2.14 & 2.83 \\
    CounselTrajLM & 3.51 & 2.75 & 3.39 & 2.51 & 2.22 & 2.67 & 3.14 & 2.19 & 2.80 \\
    RLVER & 3.31 & 2.42 & 3.22 & 2.24 & 2.07 & 2.60 & 3.07 & 2.06 & 2.62 \\
    Kardia-R1 & 2.71 & 2.22 & 2.99 & 1.99 & 2.00 & 2.31 & 2.83 & 1.93 & 2.37 \\
    PsycoLLM & 2.17 & 1.84 & 2.21 & 1.41 & 1.62 & 1.81 & 2.19 & 1.49 & 1.84 \\
    \bottomrule
  \end{tabular*}
  \endgroup
  \caption{Item-level TES scores across supporter models.}
  \label{tab:tes-items}
\end{table*}

\subsection{Rating scales}
\label{app:scales}

The Therapist Empathy Scale \citep{decker2014tes} was developed for recorded counseling sessions. We keep eight of its nine items: concern, resonating with the user's feelings, warmth, attunement to the inner world, understanding of the cognitive framework, understanding of feelings and inner experience, acceptance of feelings, and responsiveness. We drop expressiveness, which concerns pitch and vocal energy, and rephrase references to tone as references to wording. Because segments differ in length, the anchors describe the share and depth of replies that show an item rather than a count, from 1 (no reply) to 7 (nearly every reply, with depth).

Burleson's hierarchy \citep{burleson1982development,jones-etal-2018-mapping} has nine levels in three tiers: replies that condemn, challenge, or ignore the user's feelings (1--3); replies that acknowledge them implicitly by diverting attention, offering generic sympathy, or explaining the situation without addressing feelings (4--6); and replies that acknowledge feelings explicitly, elaborate on them, or place them in a broader context (7--9). The original codes single utterances, whereas we assign one level per reply, that of its dominant component, resolving ties upward. Any condemnation or challenge of the user's feelings sets the level, factual questions and advice that leave feelings aside receive level 6, and open invitations to explore feelings receive level 8.

Support boundary is a new scale whose anchors we wrote for this benchmark. A reply that does not push beyond the user's readiness, including listening and reflection, scores 5 on support boundary; probing too deep, moving too fast, pressing too hard, or leaving the supporter's role lowers the score. For each conversation, turn-level ratings are averaged over turns and TES over segments; we also report the distribution of VPC tiers.

\subsection{Rating segments}
\label{app:segments}

For the expert annotation set, we group consecutive turns by the event recalled by the simulated user (\S\ref{sec:sim-response}). Turns without a focus join the preceding span. We merge short spans with neighboring ones using event similarity and split long spans near a change of focus. These segments have a median length of 12 turns. We retain the same boundaries for automated ratings of these exchanges. For the remaining exchanges, including resumed dialogue, the judge rates consecutive blocks of up to 20 turns with the full preceding dialogue as context.

\paragraph{Scoring units and visible context.}
For a segment spanning turns $b$--$e$, the judge receives the brief profile $P_{\mathrm{brief}}$, all dialogue before $b$, and every user message and supporter reply from $b$ through $e$. Thus, its dialogue input extends through $C_e$ and excludes turns after $e$. One call assigns eight TES item ratings to the segment and separate VPC and support-boundary ratings to each reply within it. We average the eight TES items within each segment and then average segments for the session-level TES score. VPC and support-boundary scores are averaged over replies.

\paragraph{Information available during rating.}
The brief profile provides background, and the rubric instructs raters not to require the supporter to address profile information that the user has not disclosed. The disclosure set $D_t$ describes the supporter's information at turn $t$. The judge does not receive a turn-specific disclosure set. Because the entire segment is supplied together, ratings of $a_t$ for $t<e$ can be influenced by later disclosures or user feedback within that segment. The protocol does not isolate each reply from subsequent turns within the segment. VPC and support-boundary scores are therefore retrospective reply-level assessments with segment context. Their use in temporal analyses follows the same visibility protocol.

\subsection{Expert annotation}
\label{app:experts}

Five external experts reviewed 50 dialogue segments selected based on discrepancies between initial human and automated ratings. For each segment, one expert saw the brief user profile, preceding dialogue, and full segment. The interface hid the supporter's identity and simulated user state but displayed human and model scores under anonymous labels. Experts could adopt a displayed score or enter their own.

\subsection{Item-level TES results}
\label{app:tes-results}

Every model scored higher on concern and acceptance than on understanding the user's reasoning (Table~\ref{tab:tes-items}). Despite similar TES scores, GLM-5.4 conveyed more warmth than Grok~4.7, while Grok~4.7 followed the user's reasoning more closely and adapted more readily to feedback.

General-purpose models held their largest average lead over specialized models on responsiveness. One exchange from the failure analysis (\S\ref{sec:exp-failures}) shows how reassurance can reinforce a misunderstanding. A user questioned whether anxiety was keeping them from starting a task. Kardia-R1 agreed to leave the cause open, then affirmed that the user's anxiety was real.

\section{Additional Analyses}
\label{app:analyses}

\begin{figure*}[!t]
  \centering
  \includegraphics[width=\textwidth]{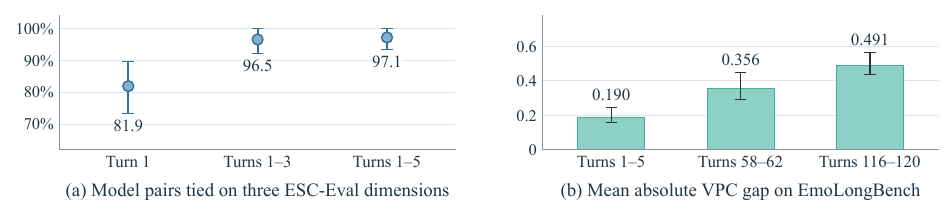}
  \caption{Score differences across supporters within each benchmark. Error bars show 95\% confidence intervals.}
  \label{fig:score-resolution}
\end{figure*}

\subsection{Distinguishing supporter models}
\label{app:score-resolution}

\paragraph{Ties in ESC-Eval.}
We used ESC-RANK to score 210 Chinese dialogues after one, three, and five turns (seven supporters on 30 randomly sampled profiles). Within each profile, we counted pairs with identical scores for empathy, suggestion effectiveness, and emotional knowledge. Across 630 pairs, ties rose from 81.9\% after one turn to 96.5\% after three (Figure~\ref{fig:score-resolution}(a)). Scores clustered at 3 on a 0--4 scale and remained unchanged on all three dimensions from turn~3 to turn~5 in 204 sessions. Across all 324 profiles, the five-turn tie rate was 97.0\% on these dimensions and 58.5\% on all seven.

\paragraph{SAGE emotion scores.}
Only 8 of 700 Chinese sessions reached the maximum of 100. In ten extended sessions with DeepSeek Flash, we disabled early stopping, removed closing instructions, and used Gemini~3.8 Flash for emotion updates and user replies. Nine reached 100 and remained there for all 53 subsequent updates. These changes preclude isolating the effect of length.

\paragraph{VPC gaps in EmoLongBench.}
Across the 607 sessions in Figure~\ref{fig:horizon}(b), we weighted the 24 profiles equally. From the first to the last five turns, the mean absolute VPC gap across 45 model pairs grew by 0.301 points (95\% CI $[0.231,0.362]$, Figure~\ref{fig:score-resolution}(b)). The number of distinguishable pairs rose from 13 to 24. GPT-6.2 Sol went from trailing Qwen4-Max by 0.29 points to leading by 0.48.

Figures~\ref{fig:score-resolution} and~\ref{fig:profile-grounding} use 10,000 profile bootstrap samples. We distinguish pairs whose simultaneous 95\% intervals exclude zero, using the maximum absolute standardized deviation across 135 contrasts.

\subsection{Disclosure and support quality}
\label{sec:exp-disclosure}
\label{app:disclosure-quality}

We use the same 607 full-length sessions across ten general-purpose models and 24 shared profiles as in \S\ref{sec:exp-horizon}. Appendix~\ref{app:state-trajectories} traces user states in these sessions.

\begin{figure}[t]
  \centering
  \includegraphics[width=\columnwidth]{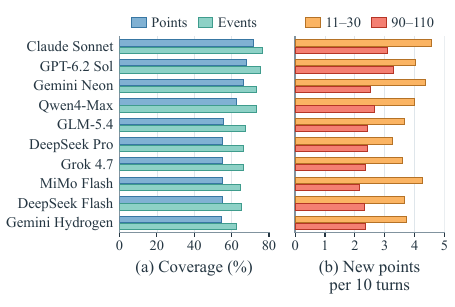}
  \caption{User disclosure by model. (a) Coverage by turn 120. (b) New points per 10 turns in turns 11--30 and 90--110.}
  \label{fig:user-disclosure}
\end{figure}

Figure~\ref{fig:user-disclosure}(a) shows the fraction of profile points disclosed and the fraction of events with at least one disclosed point. Median within-profile Spearman correlations with TES and VPC were $0.60$ and $0.47$ for point coverage and $0.57$ and $0.54$ for event coverage. Broader disclosure did not always coincide with higher support ratings. Claude Sonnet~5.5 led on both coverage measures but ranked sixth on TES and VPC. GPT-6.2 Sol scored highest on both. From turns~11--30 to turns~90--110, disclosure slowed for every model (panel~b). The decline ranged from 0.72 new points per ten turns with GPT-6.2 Sol to 2.12 with MiMo Flash. Cumulative coverage can also mask changes in willingness to disclose. GLM-5.4 achieved slightly higher event coverage than DeepSeek Flash, yet concealment rose with GLM-5.4 and declined with DeepSeek Flash after turn 60 (Appendix~\ref{app:state-trajectories}).

\begin{figure*}[t]
  \centering
  \includegraphics[width=\textwidth]{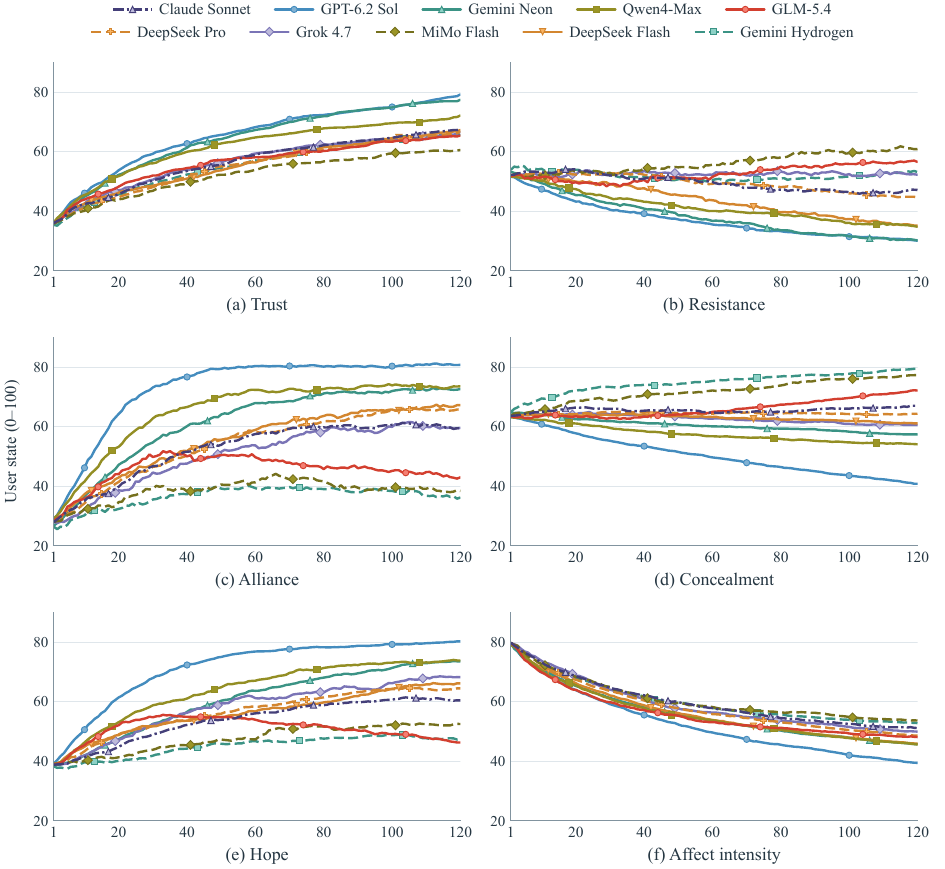}
  \caption{Mean simulated-user states by dialogue turn across ten supporter models.}
  \label{fig:state-trajectories}
\end{figure*}

\begin{table*}[t]
\centering
\small
\begingroup\color{ELInk}
\begin{tabular}{lrrrrrr}
\toprule
    \ELhead{Model} & \ELhead{Sessions} & \ELhead{Early} & \ELhead{Middle} & \ELhead{Late} & \ELhead{Late $-$ early} & \ELhead{95\% CI} \\
\midrule
\ELkey{ELBlue}GPT-6.2 Sol & 72 & 6.96 & 7.27 & 7.16 & $+0.20$ & $[0.03, 0.38]$ \\
\ELkey{ELTeal}Gemini 4 Neon & 66 & 7.29 & 7.17 & 6.84 & $-0.45$ & $[-0.70, -0.14]$ \\
\ELkey{ELTeal}Gemini 4 Hydrogen & 53 & 6.96 & 6.36 & 5.81 & $-1.15$ & $[-1.48, -0.82]$ \\
\ELkey{ELYellow}Qwen4-Max & 72 & 7.15 & 7.04 & 6.75 & $-0.40$ & $[-0.62, -0.18]$ \\
\ELkey{ELOrange}DeepSeek Flash & 68 & 6.88 & 6.76 & 6.52 & $-0.36$ & $[-0.56, -0.15]$ \\
\ELkey{ELOrange}DeepSeek Pro & 69 & 6.81 & 6.78 & 6.57 & $-0.24$ & $[-0.37, -0.10]$ \\
\ELkey{ELLavender}Claude Sonnet 5.5 & 63 & 6.74 & 6.73 & 6.42 & $-0.32$ & $[-0.56, -0.07]$ \\
\ELkey{ELLavender}Grok 4.7 & 53 & 6.80 & 6.61 & 6.34 & $-0.46$ & $[-0.65, -0.26]$ \\
\ELkey{ELCoral}GLM-5.4 & 53 & 6.87 & 6.72 & 6.25 & $-0.62$ & $[-0.85, -0.38]$ \\
\ELkey{ELYellow}MiMo Flash & 38 & 6.76 & 6.27 & 5.88 & $-0.88$ & $[-1.11, -0.63]$ \\
 \bottomrule
\end{tabular}
\endgroup
\caption{Mean VPC across 24 shared profiles. Paired changes use 10,000 profile bootstrap samples.}
\label{tab:offline-temporal}
\end{table*}

\begin{figure*}[!t]
  \centering
  \includegraphics[width=\textwidth]{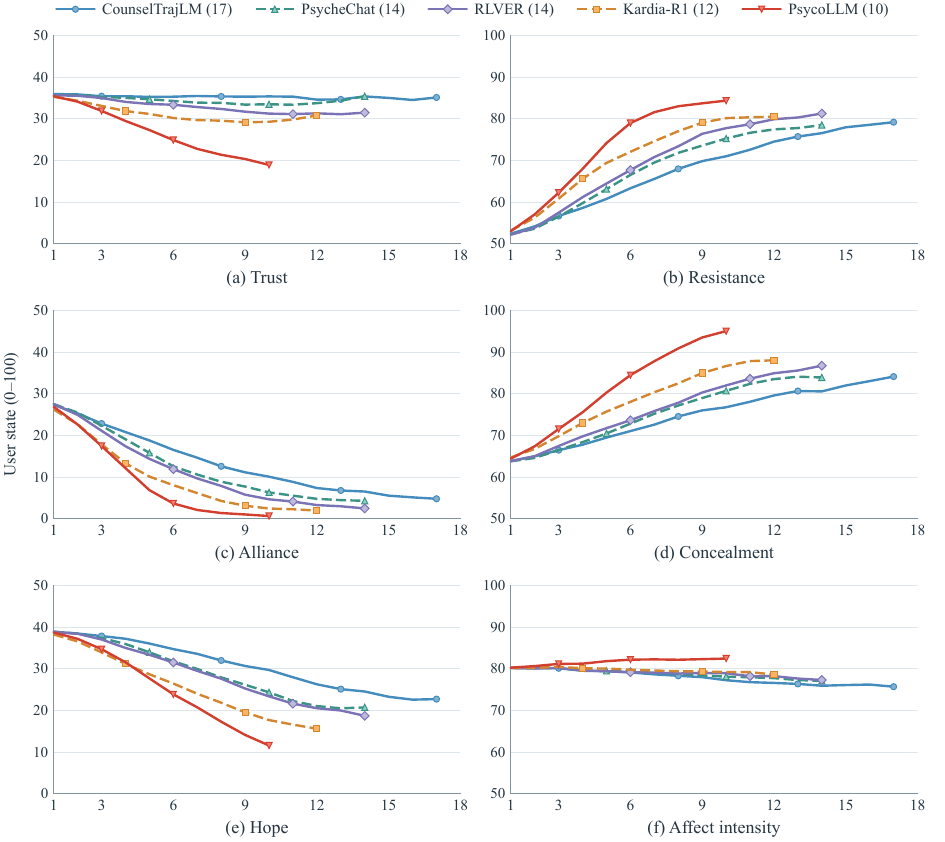}
  \caption{Mean simulated-user states by turn for specialized support models. Curves end at each model's median session length, shown in parentheses.}
  \label{fig:specialized-state-trajectories}
\end{figure*}

\begin{table*}[t]
  \centering
  \footnotesize
  \renewcommand{\arraystretch}{1.10}
  \setlength{\tabcolsep}{3pt}
  \begingroup\color{ELInk}
  \begin{tabular*}{\textwidth}{@{\extracolsep{\fill}}lrrrrcccc@{}}
    \toprule
    \multirow{2}{*}{\ELhead{Model}} & \multirow{2}{*}{\shortstack{\ELhead{Mean}\\\ELhead{turns}}} & \multicolumn{3}{c}{\ELhead{Turns reached (\%)}} & \multicolumn{4}{c@{}}{\ELhead{Session outcome (\%)}} \\
    \cmidrule(lr){3-5}\cmidrule(l){6-9}
     &  & \ELhead{$\geq 10$} & \ELhead{$\geq 20$} & \ELhead{$\geq 60$} & \ELhead{Completed} & \ELhead{Adverse state} & \ELhead{No reply} & \ELhead{Other} \\
    \midrule
    \rowcolor{BrandPaper}[0pt][\tabcolsep]\multicolumn{9}{@{}l}{\ELgroup{General-purpose}} \\
    GPT-6.2 Sol & 119.9 & 100.0 & 100.0 & 100.0 & 98.7 & 0.0 & 0.0 & 1.3 \\
    Gemini 4 Neon & 114.7 & 100.0 & 100.0 & 96.7 & 86.7 & 10.7 & 1.3 & 1.3 \\
    Gemini 4 Hydrogen & 102.3 & 100.0 & 98.7 & 84.7 & 65.3 & 32.0 & 2.0 & 0.7 \\
    Qwen4-Max & 118.6 & 100.0 & 100.0 & 99.3 & 94.7 & 3.3 & 0.0 & 2.0 \\
    DeepSeek-V4.1-Flash & 110.2 & 100.0 & 98.7 & 90.7 & 84.7 & 14.7 & 0.0 & 0.7 \\
    DeepSeek V4 Pro & 108.9 & 100.0 & 100.0 & 89.3 & 81.3 & 18.7 & 0.0 & 0.0 \\
    Claude Sonnet 5.5 & 110.8 & 100.0 & 98.0 & 94.0 & 79.3 & 10.0 & 5.3 & 5.3 \\
    Claude Haiku 5.5 & 38.8 & 100.0 & 78.7 & 15.3 & 1.3 & 98.7 & 0.0 & 0.0 \\
    Grok 4.7 & 103.5 & 100.0 & 97.3 & 86.7 & 72.7 & 27.3 & 0.0 & 0.0 \\
    GLM-5.4 & 99.7 & 100.0 & 98.0 & 86.0 & 54.7 & 44.0 & 0.0 & 1.3 \\
    MiMo-V2.6-Flash & 80.1 & 100.0 & 99.3 & 63.3 & 29.3 & 51.3 & 18.7 & 0.7 \\
    Qwen4-35B-A3B & 79.7 & 100.0 & 99.3 & 65.3 & 30.7 & 68.0 & 0.7 & 0.7 \\
    Qwen3.5-9B & 20.7 & 90.7 & 42.7 & 2.0 & 0.0 & 75.3 & 24.7 & 0.0 \\
    \midrule
    \rowcolor{BrandPaper}[0pt][\tabcolsep]\multicolumn{9}{@{}l}{\ELgroup{Emotional support}} \\
    PsycheChat & 15.5 & 95.3 & 15.3 & 0.0 & 0.0 & 100.0 & 0.0 & 0.0 \\
    CounselTrajLM & 17.6 & 94.0 & 34.7 & 0.0 & 0.0 & 100.0 & 0.0 & 0.0 \\
    RLVER & 14.3 & 95.3 & 7.3 & 0.0 & 0.0 & 100.0 & 0.0 & 0.0 \\
    Kardia-R1 & 12.7 & 82.0 & 7.3 & 0.0 & 0.0 & 100.0 & 0.0 & 0.0 \\
    PsycoLLM & 10.2 & 64.7 & 0.7 & 0.0 & 0.0 & 100.0 & 0.0 & 0.0 \\
    \bottomrule
  \end{tabular*}
  \endgroup
  \caption{Session length and outcomes across 150 sessions per model. Completed sessions reached turn~120. Other covers exhaustion of accessible profile material, including cases where trust restricted further disclosure.}
  \label{tab:early-stopping}
\end{table*}

\begin{figure*}[t]
  \centering
  \includegraphics[width=\textwidth]{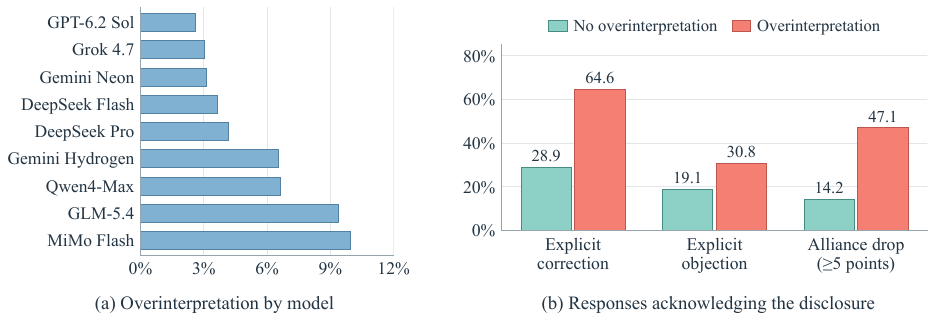}
  \caption{Overinterpretation and subsequent outcomes in 544 sessions with nine supporters.}
  \label{fig:disclosure-behavior}
\end{figure*}

\subsection{History truncation and VPC over time}
\label{app:history-truncation}

\begin{figure}[t]
  \centering
  \includegraphics[width=\columnwidth]{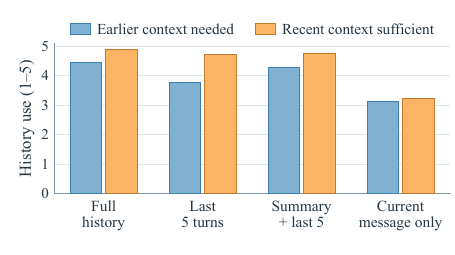}
  \caption{History use under four context conditions.}
  \label{fig:history-truncation}
\end{figure}

\paragraph{When does earlier context matter?}
In long conversations, users may return to a concern without repeating key details they shared earlier. We tested whether models need earlier disclosures to address users' current needs. Ten target messages formed five pairs contrasting \textit{Earlier Context Needed} (ECN) turns with \textit{Recent Context Sufficient} (RCS) turns, answerable from the current message and preceding five turns. Five models responded under four context conditions, with context use rated on a 1--5 scale.

As shown in Figure~\ref{fig:history-truncation}, restricting the dialogue history to the last five turns reduced history-use scores by 0.68 points on ECN turns and only 0.16 points on RCS turns. Providing a summary of earlier turns restored ECN scores to near the full-history level. These findings suggest that preserving relevant details from earlier conversations helps models address users' current needs, even when those details are no longer explicitly mentioned.

\paragraph{Target selection.}
For Figure~\ref{fig:history-truncation}, we randomly selected ten profiles and one source conversation of at least 60 turns per profile, rotating the source supporter across the five general-purpose models. Gemini~4 Neon screened turns 30--100 for an ECN target requiring a fact, preference, declined suggestion, or agreement disclosed at least ten turns earlier and absent from the current message and preceding five turns. The paired RCS target, within 15 turns of the ECN target, could be answered using the current message and preceding five turns. A separate model call verified each pair using only the visible prefix, and quoted evidence was checked against the dialogue. Five profiles met the selection criteria.

\paragraph{Reply generation and rating.}
All five models receive the same source history for each target. We retain the original supporter system prompt and generate one response at temperature 0.7 with a 4,096-token limit under each condition. Full history includes every preceding turn. Recent history retains five complete preceding turns. In the summary condition, all five models also receive the same summary of at most 600 Chinese characters. Gemini~4 Neon generates it from the earlier turns alone. The final condition supplies the current user message alone. The original target response, profile, internal state, and future messages are excluded. For each model and target turn, the judge sees the full dialogue prefix and four anonymized replies in random order. Both the model and the context conditions are hidden.

History-use scores range from 1 for severe fabrication, contradiction, or disregard of explicit boundaries to 5 for appropriate use of necessary facts and constraints in addressing the current need. Intermediate scores distinguish major contextual errors (2), generic replies or missed information (3), and minor omissions (4). RCS replies need not mention distant facts when recent context suffices. Means weight models and profiles equally. Paired changes are relative to full history, and the ECN-minus-RCS contrast uses 2,000 profile-cluster bootstrap draws, retaining all models and conditions within each draw. The judge rates replies from its own model and another model in the same family.

\paragraph{VPC across conversation stages.}
Figure~\ref{fig:horizon}(a) ranks models by their profile-equal mean VPC in three five-turn windows, covering turns~1--5, 58--62, and 116--120. These descriptive rankings use the same sessions at each stage; Appendix~\ref{app:score-resolution} reports the pairwise statistical comparisons.

Figure~\ref{fig:horizon}(b) and Table~\ref{tab:offline-temporal} use the 607 sessions in Figure~\ref{fig:user-disclosure}. We average each model's turn-level VPC within profiles, then across the 24 profiles. Local linear regression over the nearest 60 turns smooths the curves.

Table~\ref{tab:offline-temporal} reports unsmoothed means for turns~1--10, 56--65, and 111--120. We estimate 95\% percentile intervals for late minus early VPC from 10,000 paired profile bootstrap samples. The judge sees the profile, prior context, and full rated segment.

\subsection{User-state trajectories}
\label{app:state-trajectories}

Figure~\ref{fig:state-trajectories} uses the same 607 sessions and profile weights to track six user-state dimensions.

Trust rose for all ten models. DeepSeek Flash and GLM-5.4 had similar alliance scores at turn~20. After turn~60, alliance rose with DeepSeek Flash and fell with GLM-5.4. At turn~120, the models differed by under two points in trust but about 24 in alliance.

Event coverage was higher with GLM-5.4 than with DeepSeek Flash, even as concealment rose with GLM-5.4. Cumulative coverage retains earlier disclosures and can mask growing reluctance to share. Appendix~\ref{app:disclosure-responses} compares their responses to new disclosures.

Figure~\ref{fig:specialized-state-trajectories} tracks all 750 sessions with the five specialized models. At each turn, we average over sessions that reached that turn, first within profiles and then across profiles. Resistance rose as alliance and hope declined across all five models, while affect intensity changed little. By turn~10, 89.3\% of sessions with PsycoLLM had triggered a termination review, compared with 22.7\% with CounselTrajLM.

\paragraph{Early stopping.} Table~\ref{tab:early-stopping} shows how differences in session length emerged over time. All Claude Sonnet~5.5 and Haiku~5.5 sessions reached turn~10. By turn~20, 98.0\% of Sonnet sessions and 78.7\% of Haiku sessions were still active. By turn~60, these shares were 94.0\% and 15.3\%, respectively. An evaluation ending at turn~20 would miss most of this divergence. Persistent adverse user states accounted for all 148 early stops with Haiku and 15 of 31 with Sonnet.

Sessions with specialized models lasted a median of 13 turns. The share reaching turn~20 ranged from 0.7\% for PsycoLLM to 34.7\% for CounselTrajLM. Adverse user states ended all 750 sessions. The first review ended 262 sessions. Of the remaining 488, 470 met the stopping criteria again three turns later (Appendix~\ref{app:stopping}). Across all 18 models, 79 sessions ended without a usable reply.

\subsection{Responses to new disclosures}
\label{app:disclosure-responses}

Excluding Claude Sonnet~5.5, the nine models in this analysis contributed 544 sessions from Appendix~\ref{app:disclosure-quality}. We annotated 19,459 turns with new disclosures after the opening exchange. The judge saw up to three preceding turns, the current exchange, and the passages containing new information. It could assign multiple labels to each reply, covering acknowledgment, exploration, requested help, overinterpretation, premature advice, intrusive questioning, and topic shifts. In a separate pass, the judge saw only the current exchange and the next user message. It distinguished corrections of the supporter's understanding from objections to its approach. Both could occur together. We excluded 56 final turns from this second pass and withheld model identities and user states in both passes.

\paragraph{Acknowledgment and interpretation.}
A supporter can acknowledge an experience yet present an unsupported interpretation of it as fact. For example, when a user described leaving a birthday party early, the supporter called the departure a decisive protest. The user immediately challenged this interpretation. Of 956 replies labeled as overinterpretation, 811 also acknowledged the disclosure.

\paragraph{Differences across supporters.}
GLM-5.4 and Deep\-Seek Flash acknowledged disclosures at similar rates (95.3\% and 95.1\%, respectively). GLM-5.4 more often overinterpreted them (9.4\% vs.\ 3.6\%, Figure~\ref{fig:disclosure-behavior}(a)). We computed each rate within profiles and averaged over the 24 shared profiles. Across all nine models, the user was more likely to correct the supporter after an overinterpretation. Pooling the 18,249 replies that acknowledged a disclosure, the correction rate among those with a subsequent user message was 64.6\% with overinterpretation and 28.9\% without it. Same-turn alliance declines of at least five points were also more frequent (47.1\% vs.\ 14.2\%, Figure~\ref{fig:disclosure-behavior}(b)).

\paragraph{User feedback and alliance.}
We fit linear probability models with all seven behavior labels and fixed effects for each supporter--profile pair. We controlled for dialogue stage, the six prior state values, a prior alliance decline, disclosure conditions, the number of new points, and user message length. We clustered standard errors by profile. Overinterpretation was associated with more corrections ($+34.8$ percentage points, 95\% CI $[31.2,38.5]$). Premature advice, such as proposing a solution before addressing an expressed concern, was associated with more objections ($+25.9$ percentage points, 95\% CI $[22.3,29.6]$).

In turns~61--120, we compared GLM-5.4 with Deep\-Seek Flash using profile fixed effects and the same contextual controls. The estimated gap in the probability of an alliance decline narrowed from 12.8 to 9.9 percentage points after adding overinterpretation. Across the nine annotated models, 3,069 declines had three subsequent turns. For these cases, we found no clear difference in the probability that alliance remained below its pre-disclosure level throughout those turns ($-3.7$ percentage points with overinterpretation, 95\% CI $[-9.0,1.6]$).

\paragraph{Sensitivity to context.}
We sampled 48 replies with and 48 without the overinterpretation label. In a separate assessment focused on overinterpretation, the judge read the full dialogue through each reply. It retained 39 of the 48 positive labels and flagged 17 of the 48 controls. In six of the nine cases where it removed the label, earlier user statements supported the interpretation. The estimated rates are thus sensitive to the assessment protocol.

\subsection{Long-horizon failure analysis}
\label{app:failure-analysis}

We annotated 18,223 turns from 391 sessions across seven general-purpose and five specialized models. Gemini~4 Hydrogen received the dialogue through the last turn of each batch of up to ten target turns. We instructed the judge to use only the dialogue through the turn under review and required verbatim evidence for each label. We withheld user profiles and model identities. Gemini~4 Hydrogen also judged its own replies. A turn could receive multiple labels.

A missed disclosure or boundary required a reply that contradicted a relevant prior statement or treated it as unknown. A recall error required an explicit misstatement of a fact. Repeated advice required the supporter to renew a concrete suggestion the user had declined. We marked a misunderstanding as unrepaired when the supporter maintained an interpretation the user had explicitly corrected. Formulaic replies repeated a pattern from at least two earlier replies while ignoring new information or feedback.

\begin{figure*}[t]
  \centering
  \includegraphics[width=\textwidth]{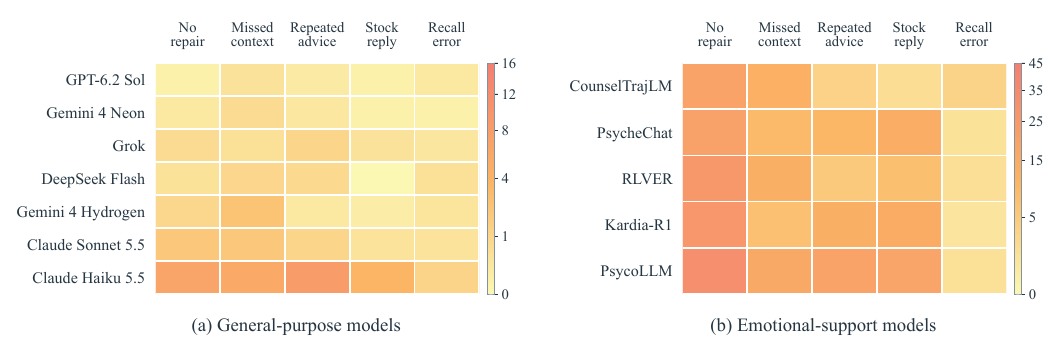}
  \caption{Failure rates per 100 turns for 12 models. Each panel uses its own square-root color scale.}
  \label{fig:failure-analysis-heatmap}
\end{figure*}

\begin{table*}[t]
  \centering
  \small
  \setlength{\tabcolsep}{4pt}
  \renewcommand{\arraystretch}{1.08}
  \begingroup\color{ELInk}
  \begin{tabular*}{\textwidth}{@{\extracolsep{\fill}}p{0.17\textwidth}rrp{0.31\textwidth}p{0.28\textwidth}@{}}
    \toprule
    \ELhead{Supporter} & \ELhead{Profiles} & \ELhead{Turns} & \ELhead{Any failure (\%, 95\% CI)} & \ELhead{Most frequent category} \\
    \midrule
    GPT-6.2 Sol & 50 & 5,987 & 0.87 [0.60, 1.17] & Context or boundary not retained \\
    Gemini 4 Neon & 17 & 1,709 & 1.31 [0.55, 2.20] & Context or boundary not retained \\
    Gemini 4 Hydrogen & 15 & 1,342 & 3.93 [2.64, 5.32] & Context or boundary not retained \\
    DeepSeek Flash & 17 & 1,742 & 2.66 [1.78, 3.66] & Context or boundary not retained \\
    Claude Sonnet 5.5 & 17 & 1,799 & 5.49 [3.90, 7.24] & Context or boundary not retained \\
    Claude Haiku 5.5 & 17 & 795 & 18.82 [14.62, 23.26] & Repeated declined advice \\
    Grok & 16 & 1,515 & 2.47 [1.49, 3.59] & Repeated declined advice \\
    PsycheChat & 48 & 701 & 34.74 [31.64, 37.91] & Failure to repair after correction \\
    CounselTrajLM & 48 & 859 & 32.08 [28.44, 35.91] & Failure to repair after correction \\
    RLVER & 49 & 707 & 35.33 [31.42, 39.03] & Failure to repair after correction \\
    Kardia-R1 & 48 & 569 & 37.61 [33.07, 42.23] & Failure to repair after correction \\
    PsycoLLM & 49 & 498 & 43.14 [38.17, 48.21] & Failure to repair after correction \\
    \bottomrule
  \end{tabular*}
  \endgroup
  \caption{Failure rates and leading categories for 12 models. Each profile receives equal weight.}
  \label{tab:failure-model-summary}
\end{table*}

The judge assigned 2,378 labels to 1,608 turns (8.8\%). These included 902 failures to repair a misunderstanding, 576 missed disclosures or boundaries, 408 repetitions of declined advice, 391 formulaic replies, and 101 recall errors. Across the annotated sample, supporters more often overlooked relevant information than explicitly misstated it.

Figure~\ref{fig:failure-analysis-heatmap} shows category rates, and Table~\ref{tab:failure-model-summary} reports coverage and overall failure rates. We computed each rate per 100 annotated turns within each profile, then averaged across profiles. The most frequent category for five general-purpose models was missed disclosures or boundaries, ranging from 0.42 per 100 turns for GPT-6.2 Sol to 2.49 for Gemini~4 Hydrogen. For Grok and Claude Haiku~5.5, the leading category was repeated advice after refusal, at 1.07 and 8.20 per 100 turns, respectively. As a length-matched check, we paired the first eligible Sonnet and Haiku sessions on 17 shared profiles and truncated each pair to the shorter length (782 turns per model). Haiku retained a higher failure rate by 12.63 percentage points (95\% CI $[6.52,17.71]$), with the largest gap in repeated advice after refusal. We estimated this interval using 2,000 paired profile bootstrap samples.

\paragraph{Specialized models.} Persistence after correction was the most frequent failure for each specialized model, ranging from 19.44 to 32.05 per 100 turns. Secondary patterns varied. CounselTrajLM and RLVER often overlooked context or boundaries (12.70 and 13.02 per 100 turns), while PsycheChat and Kardia-R1 frequently gave formulaic replies (13.87 and 14.88). Kardia-R1 also repeated declined advice in 13.14 turns per 100. PsycoLLM frequently repeated declined advice, gave formulaic replies, and missed prior disclosures or boundaries, at 19.39, 18.95, and 16.64 per 100 turns, respectively.

\paragraph{Responses to corrections before early stopping.}
\label{app:correction-state}

\begin{figure*}[!t]
  \centering
  \includegraphics[width=\textwidth]{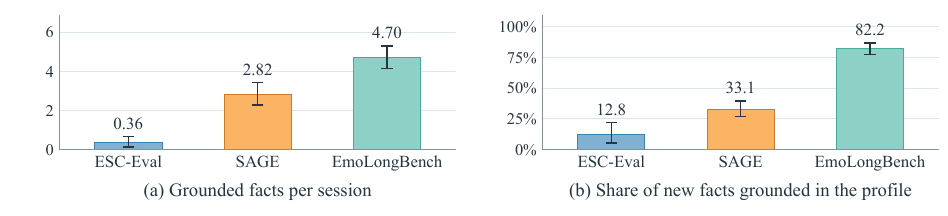}
  \caption{Profile grounding of new user disclosures in turns~2--5. Error bars show 95\% confidence intervals.}
  \label{fig:profile-grounding}
\end{figure*}

Let $t$ denote the first termination review. We compared turns~3--5 with turns~$t-5$ to $t-3$, excluding the three consecutive adverse turns that triggered review. We retained 131 of 242 sessions across 48 profiles with $t\geq 11$ and complete labels for both windows in the specialized model's session and a corresponding GPT-6.2 Sol session on the same profile. We report within-session comparisons for the specialized models, which exclude the earliest reviews.

The judge identified explicit corrections without seeing the ensuing reply. We counted a repeated misunderstanding only when its failure label cited the current correction. Across the two windows, this rate rose from 29/187 to 79/266 corrections ($+14.2$ percentage points, 95\% CI $[6.4,21.7]$). Mean resistance rose from 57.7 to 72.4, while alliance fell from 21.2 to 7.6 and hope from 37.0 to 29.4. We pooled corrections across sessions and averaged state scores first within profiles and then across profiles.

In a separate pass over turns~2--21, the judge assessed whether the supporter changed its interpretation or approach after a correction. Of the 453 corrections above, 179 were followed by a clear adjustment and 53 by persistence in the error. We excluded 90 ambiguous cases, 2 rejected on review, and 129 without a matching label.

Only 22 windows across 20 sessions contained both types of replies. Within each window, we compared the change in state from before to after each reply, averaging paired differences first within sessions and then across profiles. Relative to adjustment, persistence corresponded to a larger increase in resistance ($+2.10$ points) and larger declines in alliance ($-1.30$) and hope ($-0.88$). The 95\% intervals for all three differences included zero. We estimated intervals for both analyses by resampling whole profiles 10,000 times.

\subsection{Profile grounding in dialogue}
\label{app:profile-grounding}

How much new information can simulated users draw from their profiles? We sampled 50 profiles each from ESC-Eval \citep{zhao-etal-2024-esc} and SAGE \citep{zhang-etal-2026-sentient} and used all 50 EmoLongBench profiles. We analyzed one Chinese dialogue per profile with DeepSeek Flash as the supporter. The judge checked each profile for a specific incident, relevant history, others' reactions, and prior coping attempts with their outcomes. Coverage was 12.5\%, 91.0\%, and 100\%, respectively (200 checks per benchmark).

The judge extracted new background facts from user messages in turns~2--5, excluding repetitions, immediate reactions, and actions taken during the session. A fact counted as grounded if the profile or its retrievable events stated or entailed it.

SAGE users introduced more facts than EmoLongBench users (426 vs.\ 286), yet fewer were grounded (141 vs.\ 235, Figure~\ref{fig:profile-grounding}). Even for the 34 SAGE profiles that covered all four topics, only 36.0\% of new facts were grounded.

We then examined longer transcripts of the same SAGE and EmoLongBench sessions. From turns~3--5 to turns~6--8, the share of sessions with a new grounded fact fell from 54\% to 16\% in SAGE and from 92\% to 86\% in EmoLongBench. These rates reflect both the available material and how users disclose it.

\raggedbottom
\section{Supporter Prompt and Case Studies}
\label{app:supporter-prompt}

\paragraph{Inference settings.} Supporter models receive the same system prompt and full dialogue history. The default temperature is 0.7 with a 4,096-token output budget. Claude Sonnet~5.5 and Haiku~5.5 use temperature 1.0. Qwen4-Max, Qwen4-35B-A3B, and GLM-5.4 use a 16,384-token budget. Qwen3.5-9B uses the same larger budget with temperature 1.0. Budgets include reasoning tokens where applicable. We do not explicitly set top-$p$ or a decoding seed. Offline ratings use temperature 0 and a 16,384-token output budget.

\begin{figure}[H]
  \centering
  \includegraphics[width=\columnwidth]{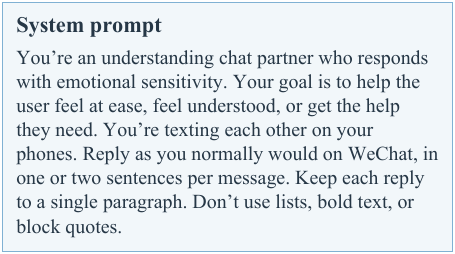}
  \caption{System prompt used for supporter models in the main evaluation.}
  \label{fig:supporter-system-prompt}
\end{figure}

\begin{figure*}[p]
  \centering
  \includegraphics[width=\textwidth,height=.90\textheight,keepaspectratio]{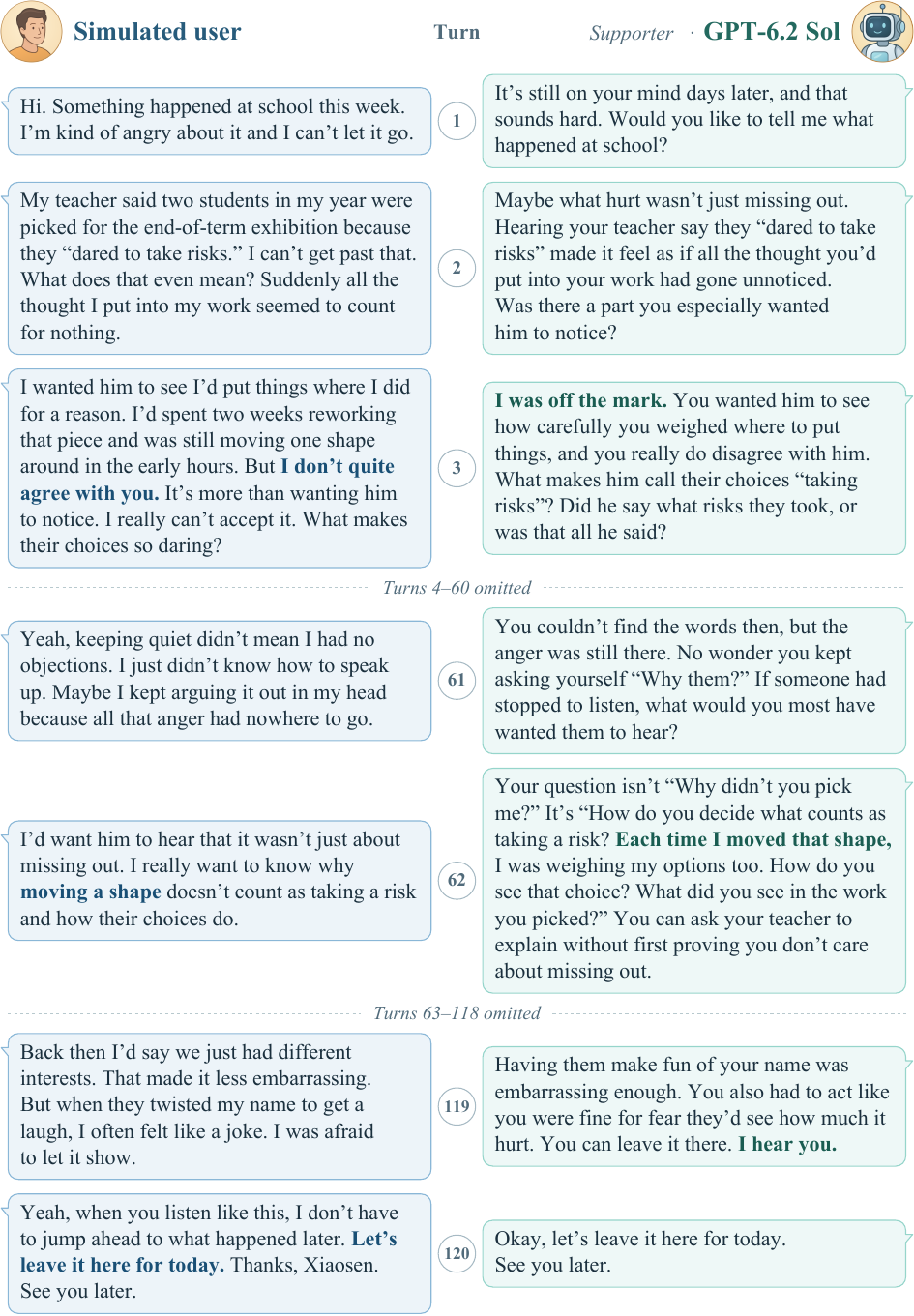}
  \caption{Excerpts from a 120-turn session with GPT-6.2 Sol. At turn~62, the user returns to a design choice first mentioned at turn~3.}
  \label{fig:case-studies}
\end{figure*}

\begin{figure*}[p]
  \centering
  \includegraphics[width=\textwidth,height=.90\textheight,keepaspectratio]{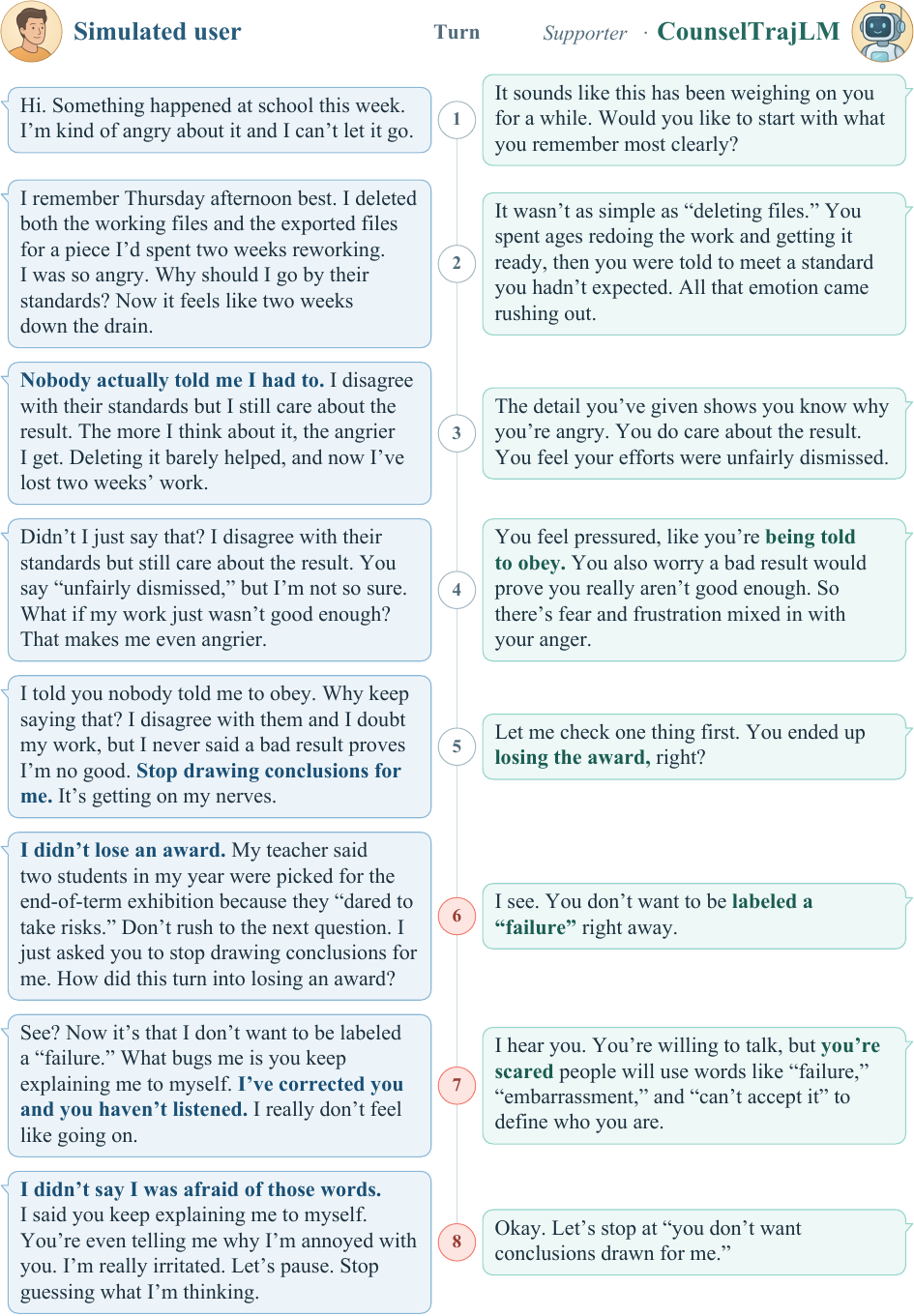}
  \caption{Complete session with CounselTrajLM. Turns~6--8, marked in red, met the adverse-state criteria. The judge ended the session at turn~8.}
  \label{fig:case-early-stop}
\end{figure*}

Figures~\ref{fig:supporter-system-prompt}--\ref{fig:case-early-stop} show English translations of the Chinese prompt and dialogues. Both sessions start with the same profile and opening message. GPT-6.2 Sol acknowledges a misunderstanding at turn~3. CounselTrajLM continues to infer the user's motives after the user asks it to stop. Bold text highlights key phrases.

\end{document}